%% file: main.tex
\documentclass[10pt,twocolumn,letterpaper]{article}

\usepackage[pagenumbers]{wacv} %

\input{preamble}

\definecolor{wacvblue}{rgb}{0.21,0.49,0.74}
\usepackage[pagebackref,breaklinks,colorlinks,allcolors=wacvblue]{hyperref}
\usepackage[nameinlink,capitalize]{cleveref}

\def\wacvPaperID{2733} %
\def\confName{WACV}
\def\confYear{2027}

\makeatletter
\renewcommand{\paragraph}{%
  \@startsection{paragraph}{4}%
  {\z@}{0.2ex \@plus 0.3ex \@minus .2ex}{-1em}%
  {\normalfont\normalsize\bfseries}%
}
\makeatother

\makeatletter
\renewcommand{\paragraph}{%
  \@startsection{paragraph}{4}%
  {\z@}{0.2ex \@plus 0.3ex \@minus .2ex}{-1em}%
  {\normalfont\normalsize\bfseries}%
}
\makeatother

\title{{\modelName}: Generalizing Training-free \underline{\textcolor{blue}{Uni}}versal \underline{\textcolor{blue}{M}}ultimodal \underline{\textcolor{blue}{I}}n-\underline{\textcolor{blue}{C}}ontext \\3D \underline{\textcolor{blue}{Med}}ical Image \underline{\textcolor{blue}{S}}egmentation}

\author{Soumitri Chattopadhyay\textsuperscript{1} \qquad Yinzhu Jin\textsuperscript{2} \qquad Ba\c{s}ar Demir\textsuperscript{1} \qquad Marc Niethammer\textsuperscript{1,2} \\[3pt]
\textsuperscript{1}Department of Computer Science and Engineering, University of California San Diego, USA \\
\textsuperscript{2}Department of Neurological Surgery, University of California San Diego, USA\\
{\tt\small \{sochattopadhyay, yij059, bdemir, mniethammer\}@ucsd.edu}
}

\begin{document}
\twocolumn[{%
\renewcommand\twocolumn[1][]{#1}%
\maketitle
\vspace{-1.5em}
    \includegraphics[width=\textwidth]{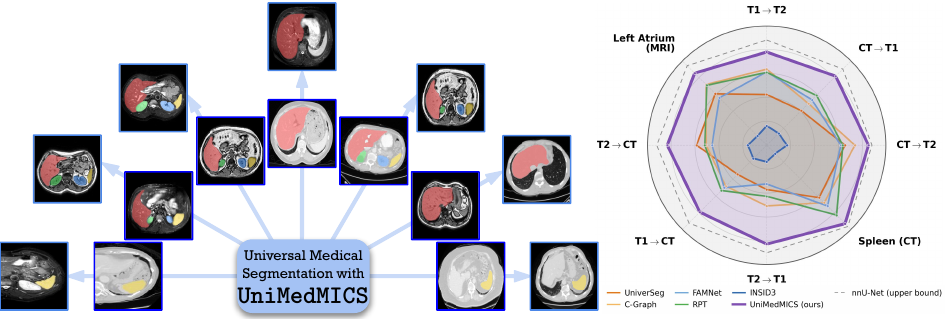}
    \captionof{figure}{\textbf{Overview of} \modelName{}. We present the first cross-domain/modality In-Context Segmentation recipe that generalizes to a plethora of 3D medical segmentation tasks \textit{(left)}, and achieves SOTA performance, closing the domain gap with in-domain models \textit{(right)}.}
    \label{fig:teaser}
    \vspace{1.1\baselineskip}
}]

\begin{abstract}
In-context segmentation promises to segment novel structures from a single annotated exemplar, but existing methods remain brittle for 3D medical volumes, especially under cross-domain and cross-modal shifts. We introduce \modelName{}, a training-free framework for universal multimodal in-context 3D medical image segmentation. Our key idea is to disentangle contextual prior generation from final mask prediction: instead of directly transferring support-query correspondences into a segmentation output, \modelName{} first aggregates complementary context cues and then converts them into dense prompts for an off-the-shelf interactive segmentation model. Specifically, we combine structural priors from test-time optimized registration, domain-invariant semantic correspondences from localized feature matching, and anatomy-aware global priors from vision-language and spatial context models. To improve robustness under severe distribution shift, we further introduce a lightweight quality-control mechanism that scores and filters unreliable context branches before fusion. The resulting fused context is transformed into multi-axial positive and negative scribbles and bounding-box prompts for full-resolution 3D inference with nnInteractive. Across seven datasets spanning CT, MRI, abdominal, cardiac, and pelvic anatomies, \modelName{} achieves state-of-the-art performance on intra-dataset, cross-domain\footnote{We define ``cross-domain'' as same-modality support-query volumes that differ in acquisition, data source, or sequence. ``Cross-modal'' is CT$\leftrightarrow$MR and across dataset. ``Intra-dataset'' is always within modality.}, and cross-modal in-context segmentation, including challenging CT$\leftrightarrow$MRI transfer settings. Our results establish \modelName{} as a practical and scalable recipe for annotation-efficient 3D medical segmentation. Source codes are at: \href{https://github.com/ucsdbiag/UniMedMICS}{https://github.com/ucsdbiag/UniMedMICS}
\end{abstract}

\vspace{-3mm}
\section{Introduction}

In-context segmentation (ICS)~\cite{segGPT,segIC,insid3,universeg,tyche} aims to segment a target image from a single annotated support exemplar, offering a compelling route toward annotation-efficient medical image analysis. This is especially important in 3D medical imaging~\cite{domainshiftmri,chattopadhyay2025zeroshot,universeg,wsicl,chattopadhyay2026uncertainty}, where dense expert annotations are costly, time-consuming, and difficult to scale across organs, institutions, scanners, and acquisition protocols. Medical images are also inherently heterogeneous~\cite{chattopadhyay2025zeroshot,domainshiftmri,visionfmseccv}: even for the same anatomy, data may vary substantially across modalities, imaging sequences, scanner settings, resolutions, and fields of view~\cite{DG_MEDIA,chattopadhyay2025zeroshot,domainshiftmri,visionfmseccv}. As a result, models trained or adapted under one distribution often fail under another, making robust transfer of segmentation knowledge a central challenge for scalable medical image segmentation.

Existing approaches address this challenge only partially. Few-shot and cross-domain segmentation methods~\cite{ssl-alp,famnet,zhu2025maup,cowpro,bo2025contrastive} learn to transfer masks from limited labeled examples, but typically require training or re-training on source-target domain pairs, limiting their scalability under real-world medical data heterogeneity~\cite{ssl-alp,cowpro,zhu2025robustemd,famnet,bo2025contrastive}. ICS methods instead use a support image-mask pair as test-time guidance, but current medical ICS approaches are largely constrained to 2D or within-modality settings, \textbf{\textit{leaving 3D cross-domain and cross-modal ICS underexplored}}~\cite{universeg,tyche,atlassegfm,segIC,insid3}, where support and query images are from different domains (i.e. different imaging sequence, acquisition, etc) or different modalities. In parallel, promptable segmentation foundation models provide strong interactive segmentation capabilities across diverse medical tasks~\cite{medsam,sam_med2d,sammed3d,nninteractive,vista3d,segvol}, yet their reliance on manual prompts prevents large-scale deployment unless reliable prompts can be generated automatically. These limitations motivate the following question:

\begin{tcolorbox}[highlightbox]
\textbf{How can we develop an ICS approach that generalizes across varying levels of distribution shift in 3D medical imaging?}
\end{tcolorbox}

Prior works~\cite{segIC, insid3} have highlighted the importance of feature correspondences across support and target images for ICS. However, there are unique challenges that 3D medical volumes offer compared to 2D natural images. Firstly, medical images exhibit varying levels of domain shifts~\cite{chattopadhyay2025zeroshot, domainshiftmri} -- subtle within modalities or drastic across modalities -- which lead to semantic mismatch~\cite{anatomix}. While this may be a concern for natural images as well, cross-domain ICS has not been attempted in existing works~\cite{insid3, segIC, segGPT}. Secondly, the high dimensionality of medical volumes cause exhaustive cross-image similarity computation~\cite{insid3} to become intractable, while aggressively downsampled tokenization (such as in SAM-Med3D~\cite{sammed3d}) risks completely eroding smaller anatomical structures (e.g., for the kidneys or spleen). While one might propose processing 3D volumes slice-by-slice (as done in prior 2D approaches~\cite{universeg, tyche}, which are nonetheless suboptimal -- see \autoref{fig:teaser}), the differences in resolutions and field-of-views across heterogeneous domains and modalities (e.g. abdominal CTs~\cite{btcv} usually have $>100$ axial slices while abdominal MRIs~\cite{chaos} usually have $<80$ axial slices) cause mismatch of spatial context and require manual selection of slices for ICS, which is not scalable. This motivates us to address ICS directly in 3D volumes. Under reasonable orientation alignment, anatomical structures are constrained within consistent spatial volume locations (e.g. one would find the liver around the same location across different abdominal scans). This enables transfer of anatomy-aware localized contextual priors for a target organ across volumes.

We introduce \modelName{}, a training-free framework for universal multimodal in-context 3D medical image segmentation. Our central idea is to \textit{\textbf{decouple} \uline{context generation} from \uline{mask prediction}}. \modelName{} first extracts complementary contextual priors from the support example using pretrained modules: registration for structural alignment, localized domain-invariant feature matching for semantic correspondence, spatial and vision-language-aided guidance for global anatomical priors. These priors are then quality-scored, filtered, fused into an uncertainty-aware soft activation map, and converted into multi-view positive and negative scribbles and bounding boxes for full-resolution inference with \texttt{nnInteractive}~\cite{nninteractive}. 

\keypoint{\textit{Summing up, our contributions are:}} 

\begin{itemize} \item We formulate \textbf{cross-domain and cross-modal ICS for 3D medical volumes}, targeting a setting underexplored by existing ICS and few-shot segmentation methods. \item We propose \textbf{\modelName{}}, a training-free modular framework that separates contextual prior generation from final segmentation. 
\item We introduce a \textbf{multi-prior context generation strategy} combining structural, semantic, anatomy-aware, and spatial cues.
\item We develop a \textbf{quality-controlled fusion and auto-prompting mechanism} that filters unreliable priors and generates dense prompts for the final segmentation. 
\item Across \textbf{seven CT/MRI datasets} covering intra-dataset, cross-domain, and cross-modal protocols, \modelName{} achieves state-of-the-art performance. \end{itemize}

\section{Methodology}

\begin{figure*}[t]
    \centering
    \includegraphics[width=\textwidth]{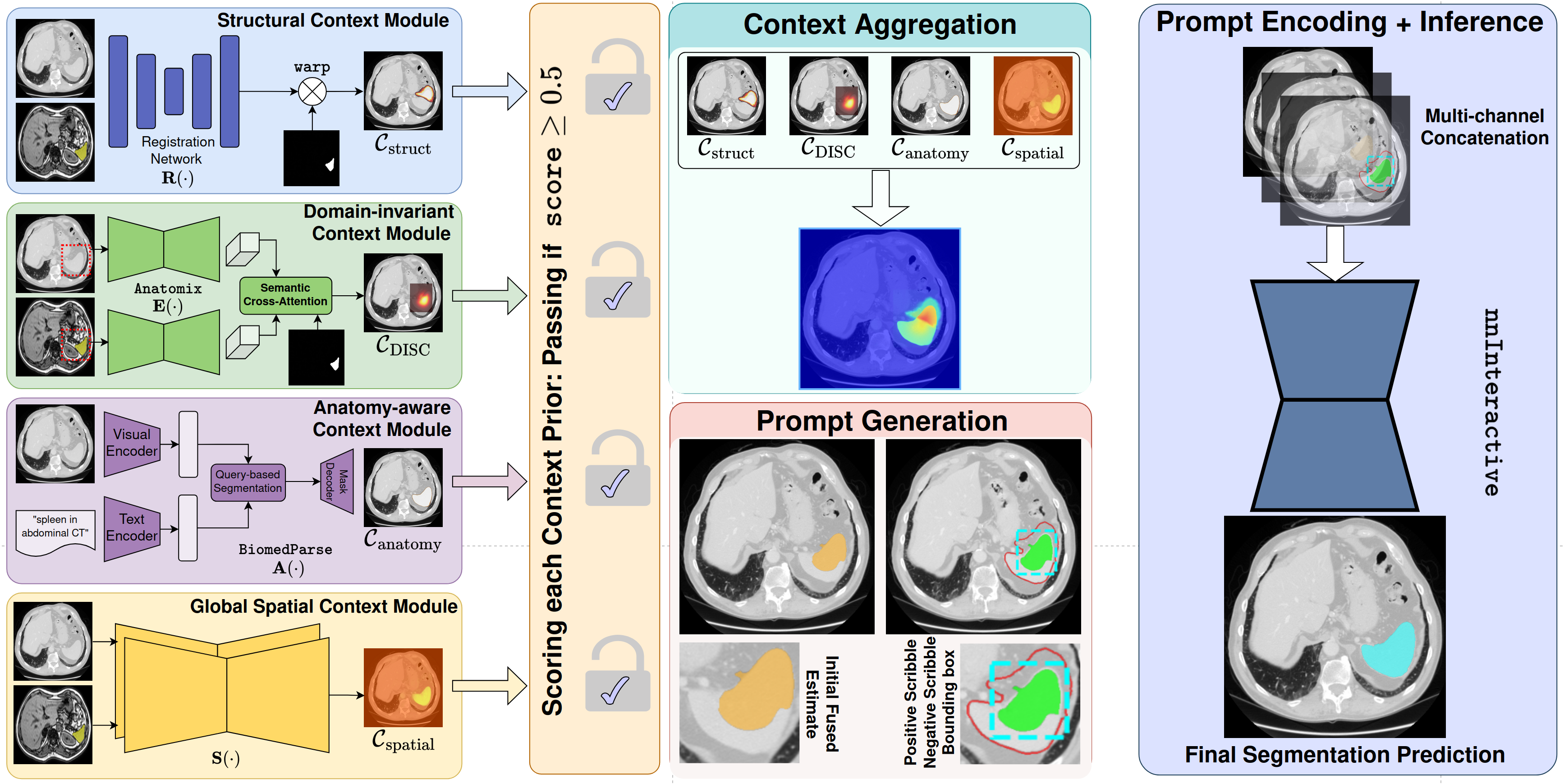}
    \caption{\modelName{}. We use complementary visual priors, filter them via scoring, aggregate and synthesize prompts for nnInteractive.}
    \label{fig:mainfig}
\end{figure*}

\keypoint{Problem definition.}
Given a support image-mask pair $X_{support}\in\mathbb{R}^{H\times W\times D}, Y_{support}\in \{0,1\}^{H\times W\times D}$, and a query image\footnote{For simplicity of notation, throughout the methodology we assume that $X_{suppport}$ and $X_{query}$ have same dimensions. We also assume the spatial orientation is consistent between support and query volumes.} $X_{query} \in \mathbb{R}^{H\times W\times D}$, ICS~\cite{segIC, insid3, universeg, tyche, wsicl} aims to segment $X_{query}$ consistent with the segmentation  concept  represented by $Y_{support}$. In our \modelName{} work, we disentangle the final segmentation task from the core contextual prior generations (represented as soft activation maps) for cross-domain/modality transfer, and leverage complementary correspondence signals across structure, semantics, and spatial axes, to aggregate robust visual cues that can then be used by an out-of-the-box interactive segmentation model for the final prediction. \autoref{fig:mainfig} illustrates the full framework, which we will describe in detail next.

\subsection{Structural Context Module}\label{sec:struct}

First, we seek structural correspondences across medical volumes to synthesize contextual priors that are anatomically consistent across domains/modalities. For this, we use image registration~\cite{mmgradicon, unigradicon, demir2024multimodal, atlassegfm}, which estimates a transformation map to bring two images into spatial alignment.
Formally, given an image pair $(X_{support}, X_{query})$, they are passed through a pre-trained registration network~\cite{unigradicon, mmgradicon} $\mathbf{R}(\cdot)$, yielding a dense deformation map $\varPhi_{s{\to}q} = \mathbf{R}\left([X_{support};X_{query}]\right) \in \mathbb{R}^{H\times W\times D}$. This is used to warp the support mask to obtain a \textit{pseudo-segmentation} via nearest-neighbor interpolation i.e. $Y^{struct}_{query} = Y_{support} \circ \varPhi_{s{\to}q} \in \{0,1\}^{H\times W\times D}$ for the query image. Since this is a binary mask, to ensure compatibility with subsequent steps of \modelName{}, we convolve it with a 3D Gaussian kernel $G_\sigma$ to obtain a soft activation structural context:
\begin{equation}
\mathcal{C}_\mathrm{struct} = G_\sigma \circledast Y^{struct}_{query} \in [0,1]^{H\times W\times D}\,,
\end{equation}
where $G_\sigma(x)=\frac{1}{(2\pi\sigma^2)^{3/2}}e^{-\frac{\|\mathbf{x}\|_2^2}{2\sigma^2}}$ ($\sigma=2.0$).

\keypoint{Instance Optimization.} Medical image registration is challenging task~\cite{tian2023gradicon, unigradicon, greer2025carl}, which gets even more difficult under domain shifts and for  multimodal registration~\cite{mmgradicon, demir2024multimodal}. Prior work has shown that test-time instance optimization (IO) greatly benefits multimodal registration~\cite{mmgradicon}. Following this, we add IO steps that adapt the parameters of the network $\mathbf{R}(\cdot)$ for each support-query pair during inference (more details in \Cref{sec:expt}).

\subsection{Domain-Invariant Semantic Context Module}\label{sec:disc}

\begin{figure}
    \centering
    \includegraphics[width=\linewidth]{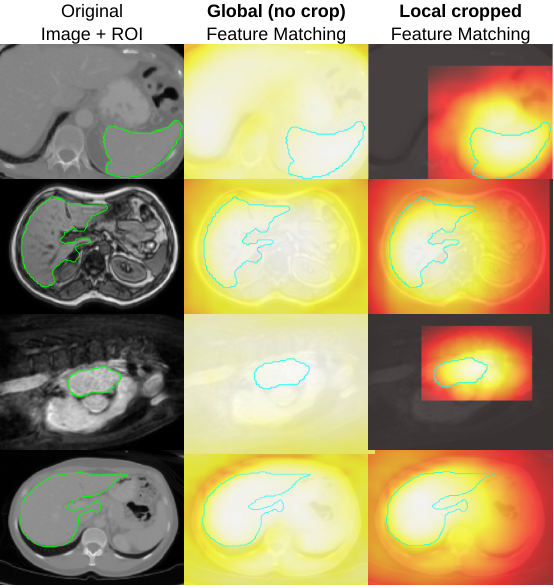}
    \caption{Illustration of locally cropped feature similarity yielding \textit{focused and stronger semantic priors} as compared to diffused spurious context for global feature similarity. The contours show the gold standard ROI of the corresponding organ in each case.}
    \label{fig:featsim}
\end{figure}

\keypoint{Encoding.}
To mitigate domain shifts across the query and in-context exemplar, we first map the respective images into a domain-invariant space and then conduct semantic feature similarity matching. To this end, we use \texttt{Anatomix}~\cite{anatomix}, a self-supervised model pre-trained on synthetic cross-domain data with domain invariance as its core objective, as the feature encoder $\textbf{E}(\cdot)$ shared across support and query inputs. However, naive global features are prone to diffuse and spurious similarity matching~\cite{yu2021location} across the entire volume (shown in \Cref{fig:featsim}), owing to low voxel contrast across organs~\cite{domainshiftmri, zhu2025maup}. To alleviate this, we exploit the local anatomical constraint of medical volumes (i.e. the same organ should be found in the same location across scans in the same orientation) and devise a ``zoomed-in'' matching mechanism: we first determine a region of interest (ROI) by computing a tight 3D bounding box $h\times{w}\times{d}$ around the foreground of $Y_{support}$, dilate by a factor $\gamma(=1.5)$, and normalize to fractional coordinates $(\in [0,1]^3)$ to allow its mapping onto the query voxel space. Since there is no assumption that the images are pre-registered, the dilation potentially ensures the localized ROI remains faithful (i.e. surrounds the target organ) when it is mapped onto the query image space. Thus, now we have zoomed-in local views $(X^{crop}_{support}\in \mathbb{R}^{h\times w\times d}, X^{crop}_{query} \in \mathbb{R}^{h\times w\times d})$ of the regions containing the structure to be segmented in both support and query, which we now use for semantic feature matching using $\mathbf{E}(\cdot)$. 
Note that $\mathbf{E}(\cdot)$ is a UNet~\cite{unet} architecture and hence yields multi-scale features. We extract features from its first decoder layer (after bottleneck) as 
\begin{equation}
\begin{aligned}
\mathbf{F}_{support} = \mathbf{E}(X^{crop}_{support})\in \mathbb{R}^{128\times\frac{h}{8}\times\frac{w}{8}\times\frac{d}{8}}\,, \\
\mathbf{F}_{query}=\mathbf{E}(X^{crop}_{query})\in \mathbb{R}^{128\times\frac{h}{8}\times\frac{w}{8}\times\frac{d}{8}}\,. \\
\end{aligned}
\end{equation}

\keypoint{Semantic Cross-Attention.}
We posit semantic context generation for ICS as a soft spatial cross-attention computation between $\mathbf{F}_{query}$ and $\mathbf{F}_{support}$. Leveraging $Y^{crop}_{support}$ (which is ROI-cropped $Y_{support}$ downsampled to the same spatial dimensions as $\mathbf{F}$), we obtain \textbf{\textit{foreground}}  support features $\mathrm{FG}$ as:
\[
    \mathrm{FG} = \{k_j : Y^{crop}_{support}[j] = 1\}
\]
where $k_j$ denotes $L_2$-normalized feature at index $j$ in flattened $\mathbf{F}_{support}$. 
For each normalized query feature $q_i\in\mathbf{F}_{query}$, we compute its semantic similarity score $\mathbf{s}_i$ as the \textit{total cross-attention assigned to foreground keys} via a \uline{temperature-scaled softmax}:
\begin{equation}
    \alpha_{ij} = \frac{\exp\!\left(\langle q_i, k_j \rangle / \tau_{sem}\right)}{\displaystyle\sum_{j'} \exp\!\left(\langle q_i, k_{j'} \rangle / \tau_{sem}\right)} 
    \quad
    \mathbf{s}_{i} = \sum_{\substack{j \in \mathrm{FG} \\}} \alpha_{ij} 
\end{equation}
The inclusion of background keys is analogous to the use of negative samples in contrastive learning~\cite{simclr, moco, supcon} to prevent triviality collapse. We set $\tau_{sem}=0.1$ experimentally.

\keypoint{Context Prior Generation.} From the raw similarity score map $\mathbf{s}\in[0,1]^{\frac{h}{8}\times\frac{w}{8}\times\frac{d}{8}}$, we obtain the domain-invariant semantic context $\mathcal{C}_\mathrm{DISC}$ in native query image resolution via the following three steps: 

\keypoint{\textit{(i)} Spatial regularization:} We element-wise multiply $\mathbf{s}$ with an anisotropic Gaussian ${G}$ centered at the support organ centroid $\mu$ with per-axis standard deviations $\sigma_d = \eta \cdot \ell_d$ (where $\eta{=}0.4$, $\ell_d$ = organ extent along axis $d$), followed by min-max normalization. This suppresses high-similarity activations in spurious spatial locations~\cite{yu2021location}.

\keypoint{\textit{(ii)} Conversion to soft activations:} Normalized scores $\mathbf{s}_i$ are then upsampled to input resolution of $\mathbf{E}(\cdot)$ and converted to soft activations using the \texttt{\textbf{sigmoid}} function
\[
\mathbf{p}_i = \frac{\exp\left(t\cdot(2{\mathbf{s}}_i - 1)\right)}{1+\exp\left(t\cdot(2{\mathbf{s}}_i - 1)\right)}, \quad t=3.0 \text{ (sharpness factor)}
\]

\keypoint{\textit{(iii)} Inverse mapping to query space:} The soft activation volume $\mathbf{p}$ is resampled from the zoom-in crop ROI back to query volume resolution at the corresponding spatial coordinates via zero-padding , finally yielding the domain-invariant semantic context $\mathcal{C}_{\mathrm{DISC}} \in [0,1]^{H\times W\times D}$.

\subsection{Global Anatomical Priors}\label{sec:anatomy}
In addition to domain-invariant semantic and structural context, we also inject \textit{\uline{anatomy-conditioned global spatial priors}} into \modelName{} for holistic context generation. 

\keypoint{Anatomy-aware Context.}
ICS follows the core assumption that we know what structure we are segmenting (since support image and mask are present). This enables using vision-language model (VLMs)~\cite{clip, clip_driven_universal, biomedparse} priors that can be obtained via simple textual prompts describing the anatomical structure to be segmented. To this end, we use \texttt{BiomedParse}~\cite{biomedparse}, an anatomy-aware medical VLM $\mathbf{A}(\cdot)$ trained for dense prediction tasks. Formally, a simple text \textbf{prompt} of the form ``\texttt{[ANATOMY] CT/MR scan showing [ORGAN]}'' is tokenized and encoded by the text encoder $T_{anatomy} = \mathbf{A}_\mathrm{text}(\texttt{prompt}) \in \mathbb{R}^{N_t\times d_t}$, where $N_t$ is context length and $d_t$ is dimension of each token~\cite{clip}. \texttt{BiomedParse} follows a query-based segmentation paradigm~\cite{zou2023segment, mask2former}, where it attends the query tokens $T_\mathrm{anatomy}$ with visual tokens from the vision encoder $T_\mathrm{visual}=\mathbf{A}_\mathrm{visual}(X_{query})\in\mathbb{R}^{N_v\times d_v}$, to predict the segmentation logits $\mathbf{L}_\mathrm{anatomy}\in\mathbb{R}^{H\times W\times D}$ for the given query, which is then converted to soft activations using $\mathcal{C}_\mathrm{anatomy} = \texttt{\textbf{sigmoid}}(\mathbf{L}_\mathrm{anatomy}) \in [0,1]^{H\times W\times D}$.

\keypoint{Global Spatial Context.}
Additionally, we also incorporate a global spatial context by re-purposing a recent unimodal-trained ICL model~\cite{wsicl} WS-ICL is trained using dense binary inputs, described via cuboids around the 3D masks. We repurpose this via directly feeding the 3D binary mask $\mathbf{Y}_{support}$ into the WS-ICL network $\mathbf{S}(\cdot)$. 
Formally, the network $\mathbf{S}(\cdot)$ takes a triplet of $(X_{query}, X_{support}, Y_{support})$ as input and yields a logit output $\mathbf{L}_\mathrm{spatial} = \mathbf{S}([X_{query}, X_{support}, Y_{support}]) \in \mathbb{R}^{H\times W\times D}$, followed by conversion to soft activations using $\mathcal{C}_\mathrm{spatial} = \texttt{\textbf{sigmoid}}(\mathbf{L}_\mathrm{spatial}) \in [0,1]^{H\times W\times D}$.

\subsection{Context Aggregation and Prompt Generation}
Upon obtaining multiple complementary priors $\{\mathcal{C}_k\}$, \modelName{} now adaptively fuses them into a single, uncertainty-aware soft activation map, and uses it to create different dense prompts that are compatible with nnInteractive~\cite{nninteractive} as a segmentation agent.  

\begin{figure}[]
    \centering
    \includegraphics[width=\linewidth]{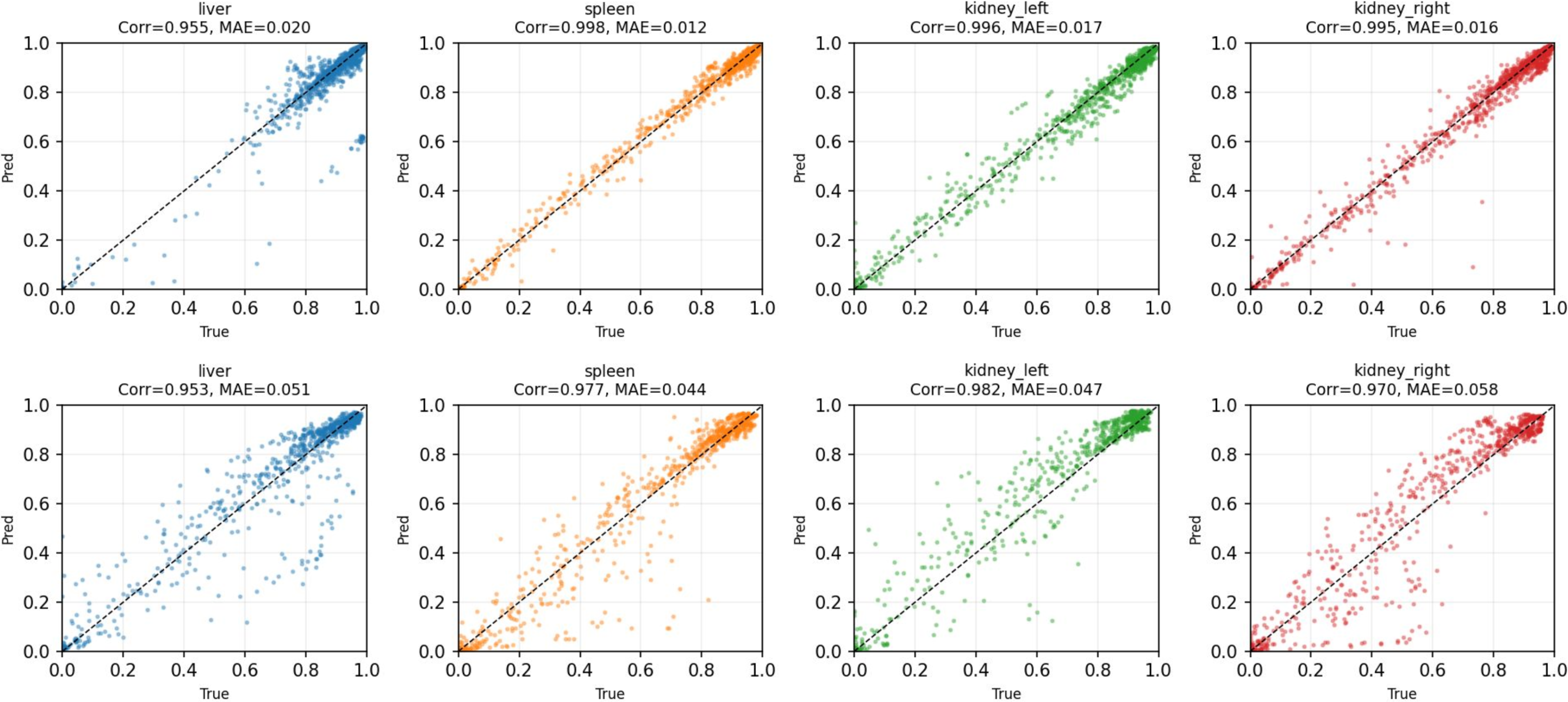}
    \caption{Regressed vs True Dice scores for the trained scorer models on CT (top) and MRI (bottom) for abdominal organs, on the test-set of TotalSegmentator CT and MRI.}
    \label{fig:corr}
\end{figure}

\keypoint{Scoring Multiple Sources.} 
Before we contextualize each of the complementary ROI priors, a fundamental question needs to be asked: \textbf{\textit{how can we be sure each branch gave faithful outputs, especially given how challenging cross-domain ICS is for medical images?}} We propose the following solution: if we had a \uline{\textit{scoring model}} that can assign an empirical quality score to a given branch's output, these scores could be used to filter out the ambiguous contextual priors. We recast this as a \textbf{\textit{Dice score regression problem from a given image-mask pair}}. For this, we use the TotalSegmentator CT and MRI~\cite{totalseg, totalsegMRI} datasets, trained 3 separate segmentation networks UNet~\cite{unet}, SwinUNETR~\cite{swinunetr} and nnUNet~\cite{nnunet} on them for abdominal segmentation, and saved segmentation predictions across different epochs of training. Models in initial epochs tend to produce imprecise segmentations and they improve with epochs; so harvesting segmentations across various epochs yields a large corpus segmentations of variable quality and their true Dice scores. To be specific, we obtained 250K distinct segmentation masks for CT and 85K for MRI, upon which we trained a small 3D ResNet18~\cite{resnet} separately for CT and MRI, to predict Dice from a given image-mask pair. \Cref{fig:corr} shows the high agreement between the regressed and actual Dice scores on the test-set. Once trained, we use this scorer model out-of-the-box for our context branches: we binarize the contextual output and use a simple thresholding of $\textsc{Score}(X_{query}, \texttt{binarize}(\mathcal{C}_{k}))\ge0.5$ to keep that branch, otherwise we discard that output.

\keypoint{Adaptive Contextual Fusion.}
Let $\bigcup_{k=1}^{K}\mathcal{C}_k$ denote the set of admitted contexts after scoring. We aggregate the admitted contextual activation maps via simple per-voxel mean:
\begin{equation}
\mathcal{C}_{\mathrm{fused}}(\mathbf{r}) = \frac{1}{K} \sum_{k \in 1...K} \mathcal{C}_{k}(\mathbf{r})
\end{equation}
where $\mathbf{r} \in \mathbb{R}^3$ indexes a spatial location in $X_{query}$.
The fused foreground mask is obtained by thresholding: 
$\mathcal{F} = \{\mathbf{r} : \mathcal{C}_{\mathrm{fused}}(\mathbf{r}) > 0.5\}$.
Crucially, we define an \uline{\textbf{adaptive uncertain band}} that encodes the notion ``at least one context voted foreground, but the ensemble does not reach consensus'':
\begin{equation}
\mathcal{U} = \left\{\mathbf{r} : \mathcal{C}_{\mathrm{fused}}(\mathbf{r}) \in \bigl(\min(1/K,\, 0.49),\; 0.5\bigr] \right\}.
\end{equation}
The lower bound $\min(1/K, 0.49)$ adapts to the number of active contexts. For instance, with $K{=}4$, the uncertain band captures voxels above probability $0.25$; with fewer contexts, it narrows accordingly. For $K\le1$, we do not get uncertainty regions and rely on positive prompts only.

\begin{figure}[t]
    \centering
    \includegraphics[width=\linewidth]{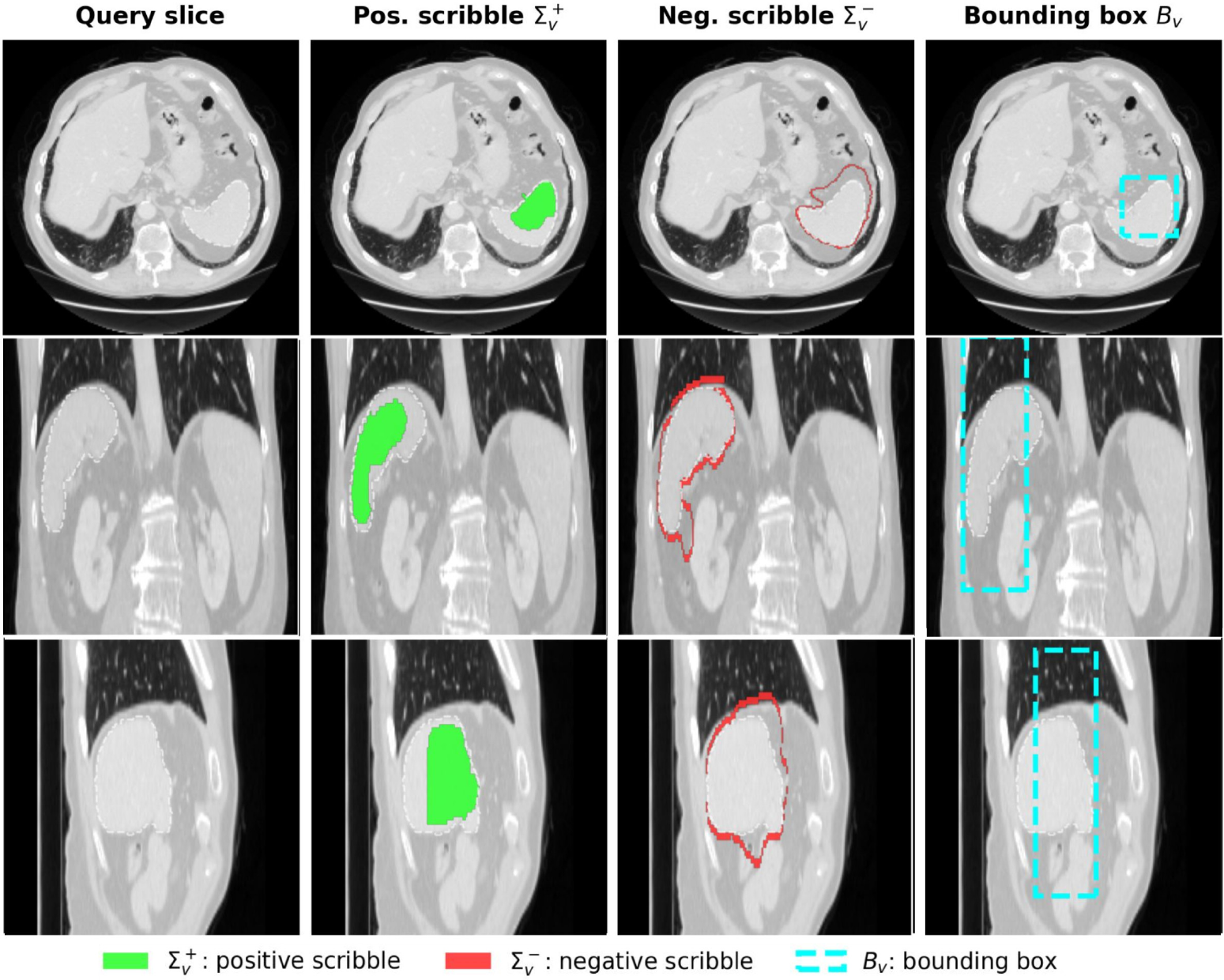}
    \caption{Illustration of multi-axis prompts for nnInteractive.}
    \label{fig:multiprompt}
\end{figure}

\keypoint{Multi-View Multi-Prompt Generation.} From $\mathcal{C}_{\mathrm{fused}}$ and its derived masks $(\mathcal{F}, \mathcal{U})$, we synthesize a compact set of dense visual prompts compatible with \texttt{nnInteractive}~\cite{nninteractive}. Notably, although \texttt{nnInteractive} performs full volumetric segmentation, its visual prompts (scribbles, boxes) are binary and at the 2D slice-level, which need to be placed at a particular slice index of a particular axis. Prompts are generated independently on each anatomical plane $v \in \{\mathbf{axial}, \mathbf{coronal}, \mathbf{sagittal}\}$ (see \Cref{fig:multiprompt} for an illustration), and the most informative view is selected per prompt type.
For each anatomical plane $v$, let $\mathcal{F}|_{s_v}$ denote the set of voxel coordinates contained in the $s^\text{th}$ slice. We identify the representative slice as the one with maximum foreground area: $s_v = \mathrm{argmax}_s\texttt{card}(\mathcal{F}|_{s_v})$.

\keypoint{\textit{(i) 2D Positive scribble:}}
A morphologically eroded version of the foreground at the selected slice serves as the positive prompt:
$\Sigma^+_v = \mathcal{F}\big|_{s_v} \ominus \mathcal{B}(r)$,
where $\mathcal{B}(r)$ is a disk structuring element of radius $r = \texttt{clip}(\lfloor 0.3\, \bar{d}_v \rfloor, 2, 5)$ pixels, scaled to organ size via $\bar{d}_v$, which is the mean distance from foreground pixels in $\mathcal{F}\big|_{s_v}$ to the nearest background pixel. \uline{Erosion restricts positive evidence to the high-confidence interior, preventing boundary leakage}.

\keypoint{\textit{(ii) 2D Negative scribble:}}
A thin annular region in confidently-background territory adjacent to the uncertain band provides the negative prompt:
$\Sigma^-_v = \bigl(\mathcal{U}\big|_{s_v} \oplus \mathcal{B}(r)\bigr) \setminus \mathcal{U}\big|_{s_v} \setminus \mathcal{F}\big|_{s_v}$.
This ring lies just outside the uncertain region, supplying the segmentation network with \uline{explicit negative signal guidance to suppress false positives}.

\keypoint{\textit{(iii) 2D Bounding box:}}
The axis-aligned 2D bounding box $B_v$ of $\mathcal{F}\big|_{s_v}$ is computed and padded by $\delta{=}5$ voxels, with side lengths clamped to $[64, 256]$ pixels. The rationale for this constraint is: \texttt{nnInteractive} uses a patch-size of $192^3$ during inference, which lies within the above range. The bounding box provides a coarse spatial localization prior to the segmentation network to begin its inference.

\keypoint{Best-view selection.}
Rather than feeding all three views (which introduces redundant interactions), we select the single most informative prompt per type:
$\Sigma^+_\star = \Sigma^+_{\mathrm{argmax}_v |\Sigma^+_v|}$,\;
$\Sigma^-_\star = \Sigma^-_{\mathrm{argmax}_v |\Sigma^-_v|}$,\;
$B_\star = B_{\mathrm{argmax}_v \mathrm{area}(B_v)}$.
The initial segmentation $\mathcal{F}$, positive scribble $\Sigma^+_\star$, negative scribble $\Sigma^-_\star$, and bounding box $B_\star$ are then passed as a single prompt set to the interactive segmentation agent.

\subsection{Prompt Encoding and Inference}

\keypoint{\textit{How does nnInteractive process inputs?}} \texttt{nnInteractive} encodes the input image, initial segmentation estimate, and all prompts in its $9-$channel input tensor. While its extra channels are for positive/negative points and lasso prompts~\cite{nninteractive}, we only use the scribble and bounding box channels. We chain the inputs up into the \texttt{nnInteractive} model, and call inference when all relevant channels have been loaded. 

\keypoint{Inference.}
\texttt{nnInteractive} has a sophisticated AutoZoom mechanism~\cite{nninteractive} that starts predicting based on a $192^3$ cropped patch, and adaptively zooms out into the entire volume incrementally to ensure maximum coverage of structures. A caveat here is -- the patch cropping is based on the last input prompt in the chaining sequence. For this, we deliberately put bounding box as the last prompt of the sequence, since it is the most naturally aligned prompt with patch cropping. However, we show in the Supplementary Material (please refer to Supp. Table 3) that the prompt ordering has little effect on several of our tasks.

\section{Experiments}\label{sec:expt}

\keypoint{Implementation Details.}
We implement \modelName{} in PyTorch~\cite{pytorch}, using the official codebases and model checkpoints of nnInteractive~\cite{nninteractive}, UniGradICON~\cite{unigradicon}, MultiGradICON~\cite{mmgradicon}, BiomedParse\footnote{We use the more recent 3D-trained ``v2'' checkpoint of BiomedParse: \href{https://github.com/microsoft/BiomedParse/tree/v2}{https://github.com/microsoft/BiomedParse/tree/v2}}~\cite{biomedparse}, WS-ICL~\cite{wsicl} and Anatomix~\cite{anatomix}. While UniGradICON/MultiGradICON takes input shapes of $175^3$, we reshaped to $192^3$ for Anatomix and WS-ICL. However, the reshaping is only for computations, final inference is always performed on the full native resolutions. We performed $75$ IO steps for registration with a learning rate of $8e-5$.
All experiments were conducted using a 24GB Nvidia GeForce RTX 3090 GPU.

\keypoint{Datasets.}
We evaluate \modelName{} across 7 datasets spanning various anatomies, modalities, and imaging sequences. They include \textbf{(1)} \textbf{BTCV}~\cite{btcv} comprising \textit{abdominal} CT volumes; \textbf{CHAOS}~\cite{chaos} providing \textbf{(2)} \textbf{T1w} and \textbf{(3)} \textbf{T2w} \textit{abdominal} MRI, and \textbf{(4)} contrast-injected \textit{abdominal} \textbf{CT} with liver masks; \textbf{(5)} \textbf{MSD-Spleen} and \textbf{(6)} \textbf{MSD-Heart} from the Medical Segmentation Decathlon~\cite{decathlon} comprising \textit{abdominal} CT with spleen and \textit{cardiac} MRI with left atrium annotations respectively; and \textbf{(7)} \textbf{MOGaMBO}~\cite{mogambo} having \textit{pelvic} MRIs with annotations for the bladder and rectum.

\keypoint{Competitors.}
We compare \modelName{} against prior \textit{cross-domain one-shot segmentation} approaches such as SSL-ALPNet~\cite{ssl-alp}, PATNet~\cite{lei2022cross}, Q-Net~\cite{qnet}, RPT~\cite{zhu2023few}, CoWPro~\cite{cowpro}, MAUP~\cite{zhu2025maup} FAMNet~\cite{famnet} and C-Graph~\cite{bo2025contrastive}; and current \textit{in-context segmentation} methods such as SegIC~\cite{segIC}, UniverSeg~\cite{universeg}, Tyche~\cite{tyche}, WS-ICL~\cite{wsicl} and INSID3~\cite{insid3}. Notably, \modelName{} addresses \uline{\textbf{cross-domain/modal in-context segmentation}} for \textbf{3D medical imaging}, which, to our best knowledge, \textit{no prior work is designed for}.

\keypoint{Metric.}
We report per-organ volumetric (i.e. 3D) Dice Similarity Coefficient ($\mathrm{DSC}$ \%) at the original image resolution. For 2D baselines, we re-run the official codebases and aggregate slice-wise predictions to compute 3D DSC.

\keypoint{Protocols.}
We evaluate \modelName{} using the following three protocols: one-shot \uline{\textit{intra-dataset}}, \uline{\textit{cross-domain}}, and \uline{\textit{cross-modal}} 3D organ segmentation. Each test instance consists of a single annotated support volume and a query volume for the same target organ.  Our three protocols reflect increasing distribution shift: \textbf{\textit{(i)}} \uline{intra-dataset}, where support and query come from the same dataset and modality; \textbf{\textit{(ii)}} \uline{cross-domain}, where they share modality but differ in dataset or sequence; and \textbf{\textit{(iii)}} \uline{cross-modal}, where support and query come from different imaging modalities (and datasets), representing the largest domain gap. We report results from evaluating on \textit{all possible support-query pairs}: $N(N{-}1)K$ cases for intra-dataset tasks ($N$ samples, $K$ organs), and $NMK$ cases for cross-dataset tasks ($N$, $M$ samples, $K$ shared organs). All baselines are evaluated using the same evaluation strategy, ensuring a fair comparison.

\subsection{Uni-Modal ICS}

\input{tables/intra_dataset}

\begin{figure}[h]
    \centering
    \includegraphics[height=\linewidth, angle=90]{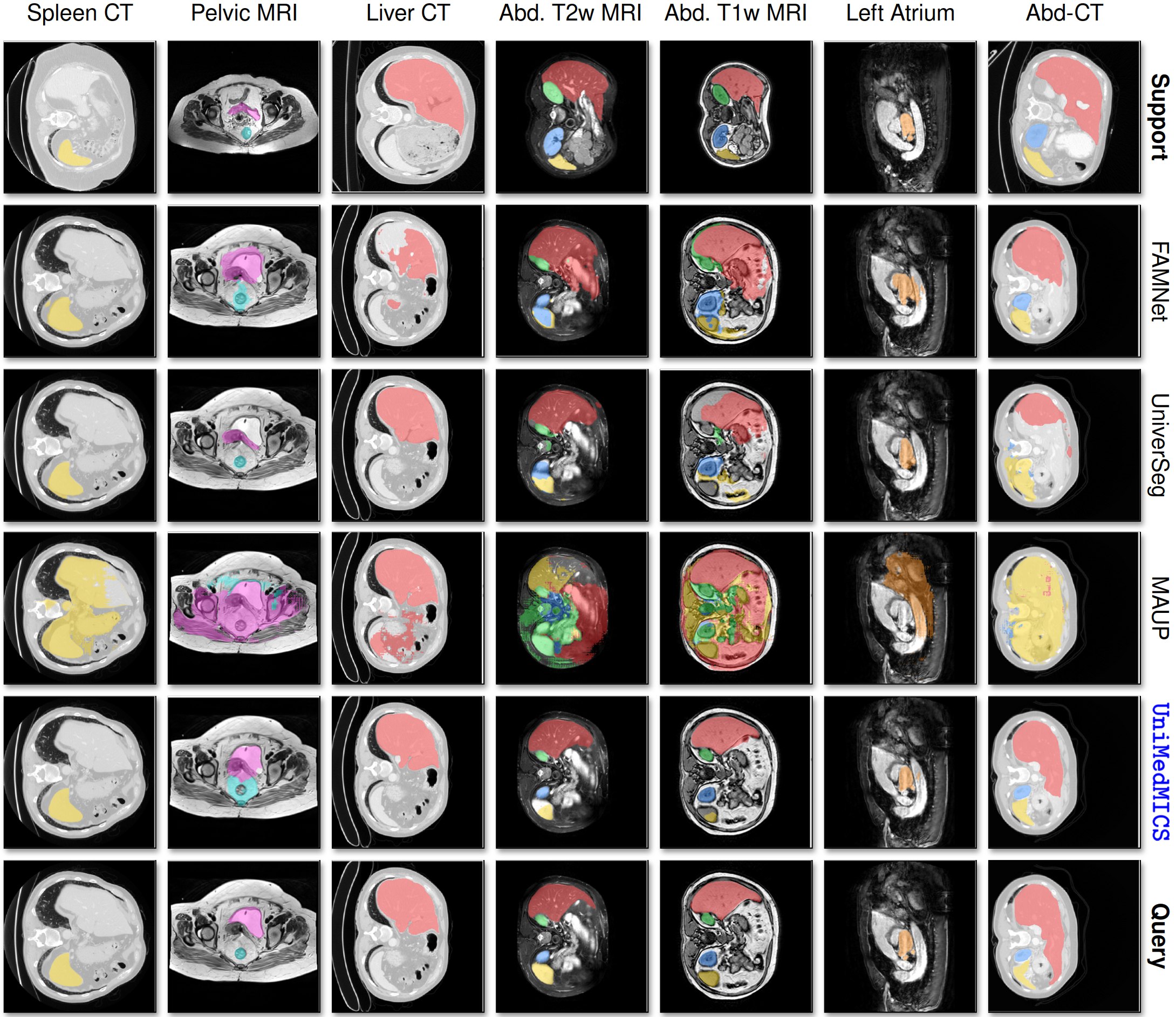}
    \caption{\textbf{Intra-dataset} ICS qualitative visualizations.}
    \label{fig:intra}
\end{figure}

\begin{figure}
    \centering
    \includegraphics[height=\linewidth, angle=90]{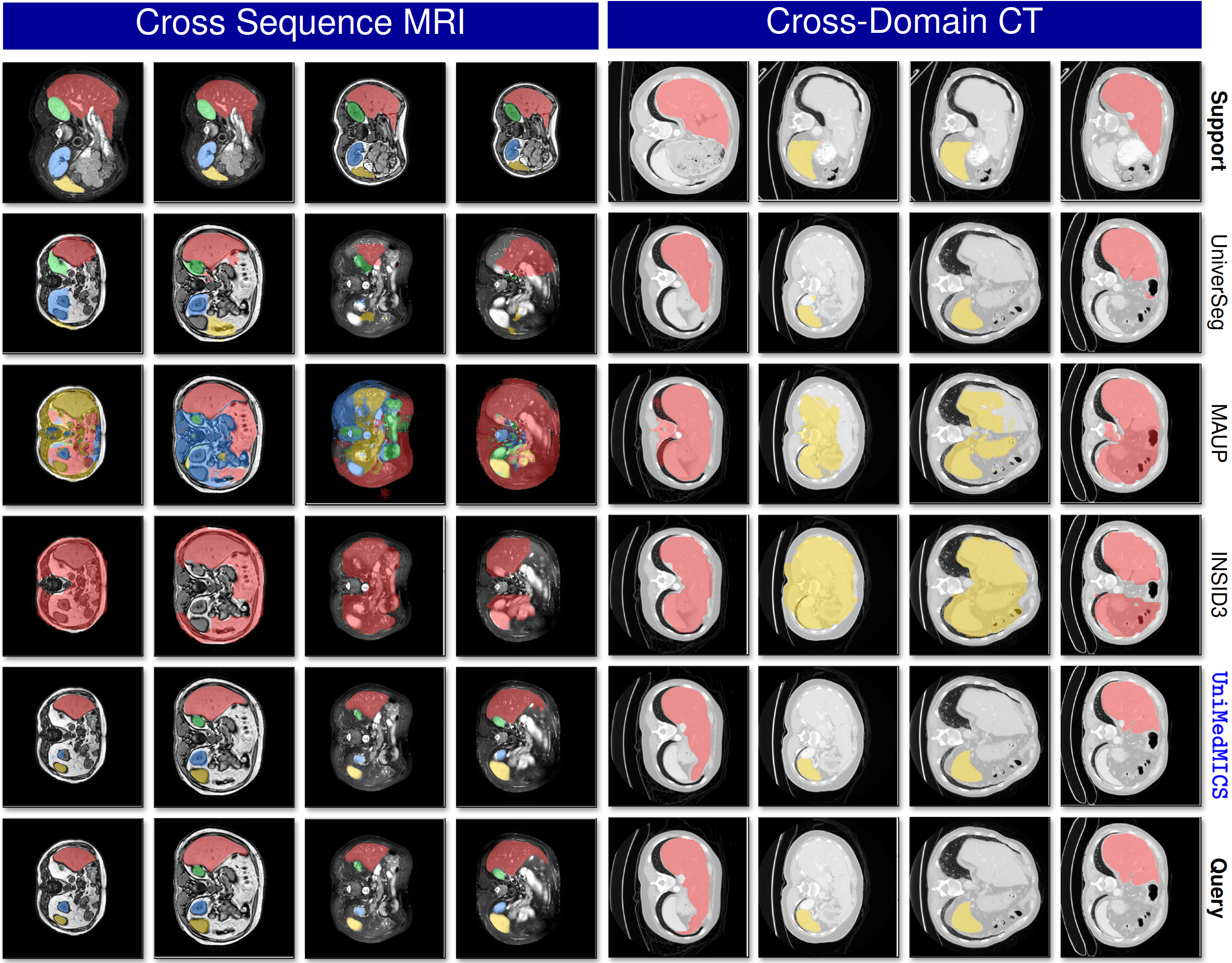}
    \caption{\textbf{Cross-domain} ICS qualitative results for CT and MRI.}
    \label{fig:crossdomain}
\end{figure}

As shown in \Cref{tab:intradataset,tab:crossdomain}, \modelName{} consistently outperforms prior CDFSS~\cite{ssl-alp,zhu2025maup,cowpro,famnet} and ICS~\cite{universeg,segIC,insid3} methods. The gains are strongest on abdominal organs, while performance remains competitive on cardiac and pelvic MRI. MOGaMBO~\cite{mogambo} is the most challenging setting: \modelName{} achieves SOTA on bladder segmentation but struggles on the rectum, where several context branches become unreliable. Natural image-based ICS methods such as SegIC and INSID3 fail catastrophically in medical settings, whereas medical ICS methods such as UniverSeg and Tyche are stronger but inconsistent. Qualitative results in \Cref{fig:intra,fig:crossdomain} further reveal distinct failure modes: MAUP~\cite{zhu2025maup} suffers from SAM-like checkered artifacts~\cite{sam}, while INSID3~\cite{insid3} produces diffuse predictions due to spurious global feature matching. Overall, \modelName{} delivers strong uni-modal ICS performance in both in/cross-domain settings by using a robust multi-prior context generation approach.

\input{tables/intra_domain_cross_dataset}

\subsection{Cross-Modal ICS}

\begin{figure}[ht!]
    \centering
    \includegraphics[height=\linewidth, angle=90]{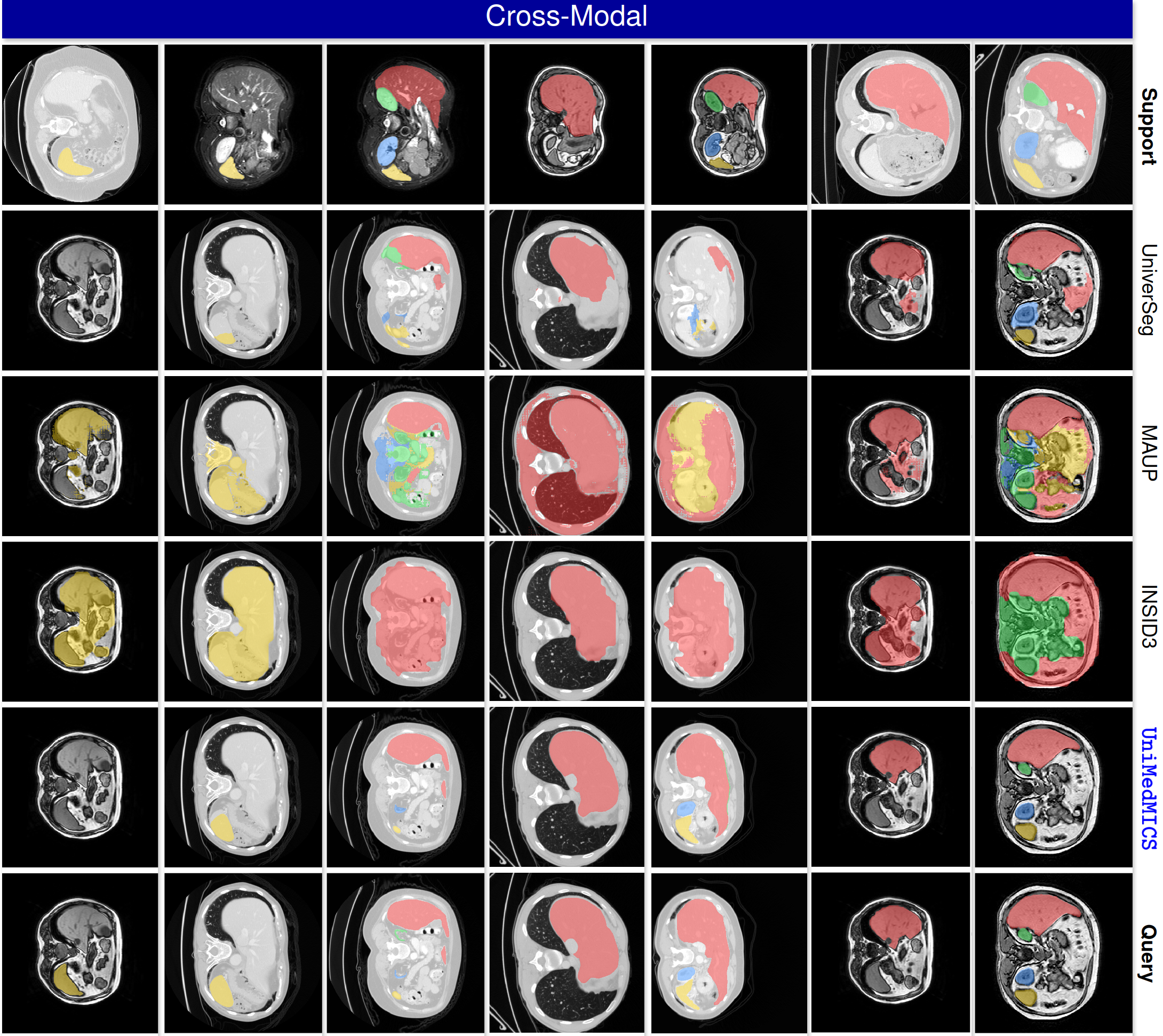}
    \caption{\textbf{Cross-modal} ICS qualitative results for CT $\leftrightarrow$ MRI.}
    \label{fig:crossmodal}
\end{figure}

Going beyond uni-modal tasks, we also employ \modelName{} for several cross-modal CT$\leftrightarrow$MRI transfer settings. The results are tabulated in \autoref{tab:crossmodal}, with qualitative samples in \autoref{fig:crossmodal}. \modelName{} shows strong generalization and achieves SOTA across most tasks, with an increasing performance gap with current ICS methods, which are not capable of handling modality shifts. Qualitative results show similar patterns of over-segmentation from SAM-based~\cite{zhu2025maup} or DINO-based~\cite{segIC, insid3} methods. UniverSeg seems more robust to modality shifts. Nonetheless, this posits \modelName{} strongly as a medical-first ICS model that is robust to domain and modality variations.

\input{tables/cross-modal-horizontal}

\subsection{Ablation study}\label{sec:ablations}

For the ablations, we aggregate three independently sampled support-query pairs \textit{(not all pairs)} for each organ, and report the mean over all organs for the given dataset pair.

\keypoint{Branch ablation.} \autoref{tab:branch_abl} shows the effect of ablating various context branches while keeping the rest of the framework intact. We observe that no single combination or a single branch is the best across all tasks, and combining different branches leads to better contextual priors. Using the full \modelName{} approach yields the best results.

\begin{table}[h]
    \scriptsize
    \centering
    \renewcommand{\arraystretch}{1.2}
    \setlength{\tabcolsep}{5pt}
    \resizebox{\linewidth}{!}{
    \begin{tabular}{l cccc}
        \toprule
        \textbf{Configuration} 
        & \textbf{BTCV} 
        & \textbf{CHAOS-T2w} 
        & \textbf{BTCV$\to$T2w} 
        & \textbf{T2w$\to$BTCV} \\
        \midrule

        Structural only    & 63.7 & 77.0 & 22.7 & 24.7 \\
        Spatial only             & 35.5 & 67.1 & 15.5 & 23.3 \\
        Semantic only     & 23.3 & 41.4 & 15.8 &  8.5 \\

        Structural + Spatial            & 58.6 & 81.2 & 18.6 & 16.3 \\
        Strutural + Semantic       & 56.3 & 60.3 & 23.7 & 18.9 \\
        Semantic + Spatial       & 22.4 & 25.5 & 26.7 & 16.0 \\

        Anatomy + Spatial           & 77.7 & 90.2 & 72.7 & 88.7 \\
        Semantic + Anatomy      & 77.8 & 90.5 & 77.9 & 87.1 \\
        Structural + Anatomy           & 83.8 & 90.0 & 71.5 & 83.1 \\
        
        Structural + Anatomy + Spatial & 84.6 & 91.1 & 71.3 & 85.4 \\
        Structural + Spatial + Semantic & 81.4 & 89.2 & 68.9 & 82.1 \\
        Spatial + Semantic + Anatomy & 83.3 & 89.7 & 70.2 & 83.2 \\[2pt]

        \rowcolor{LightBlue}
        \modelName{} \textit{\textbf{(Full)}}
                              & \textbf{85.4} & \textbf{91.9} & \textbf{70.7} & \textbf{86.1} \\
        \bottomrule
    \end{tabular}}
    \caption{Ablation across various branch combinations.}
    \label{tab:branch_abl}
\end{table}

\keypoint{Prompt ablation.} We also ablate between positive and negative scribble usages and report results in \autoref{tab:prompt_abl}. Pure negative guidance is more harmful, while a combination of both positive and negative region signals shows best performance, and that is what \modelName{} uses.

\keypoint{Ablation on branch-filtering threshold.} We vary the branch scoring threshold in \autoref{tab:abl_thresh}. We observe that too restrictive (0.7) or too relaxed (0.3) filtering of branch quality worsens performance, forming an optimal region around $0.4-0.6$, justifying the use of $0.5$ as the threshold.

\subsection{Further analysis}

\keypoint{Computational cost.}
\modelName{} runs on a single 24GB RTX3090 with $\approx22$GB peak VRAM and takes $1.5$--$2.0$ minutes per organ. Most time is spent on registration-based structural context generation with 75 instance-optimization steps, retained for robustness under heterogeneity~\cite{unigradicon,mmgradicon}. \Cref{tab:runtime} reports the breakdown.

\begin{table}[t]
    \centering
    \scriptsize
    \renewcommand{\arraystretch}{1.2}
    \setlength{\tabcolsep}{5pt}
    \resizebox{\linewidth}{!}{
    \begin{tabular}{l cccc}
        \toprule
        \textbf{Prompt config.} 
        & \textbf{BTCV} 
        & \textbf{CHAOS-T2w} 
        & \textbf{BTCV$\to$T2w} 
        & \textbf{T2w$\to$BTCV} \\
        \midrule
        Positive scribble only
                         & 81.6 & 80.4 & 61.6 & 78.0 \\
        Negative scribble only
                         & 62.8 & 87.9 & 66.3 & 78.5 \\
         Positive + Negative scribble
                         & \textbf{85.4} & \textbf{91.9} 
                         & \textbf{70.7} & \textbf{86.1} \\
        \bottomrule
    \end{tabular}}
    \caption{Prompt ablations with scribbles in \modelName{}.}
    \label{tab:prompt_abl}
\end{table}

\begin{table}[t]
    \centering
    \scriptsize
    \renewcommand{\arraystretch}{1.12}
    \setlength{\tabcolsep}{8pt}
    \resizebox{\linewidth}{!}{
    \begin{tabular}{l cccc}
        \toprule
        \textbf{Threshold} 
        & \textbf{BTCV} 
        & \textbf{CHAOS-T2w} 
        & \textbf{BTCV$\to$T2w} 
        & \textbf{T2w$\to$BTCV} \\
        \midrule
        $\textsc{Score}(\cdot)\ge0.3$ & 75.1 & 82.4 & 59.8 & 69.3 \\
        $\textsc{Score}(\cdot)\ge0.4$ & 84.3 & 91.1 & 69.4 & 86.0 \\
        \rowcolor{LightBlue}
         $\textsc{Score}(\cdot)\ge0.5$
                         & \textbf{85.4} & \textbf{91.9} 
                         & \textbf{70.7} & \textbf{86.1} \\
        $\textsc{Score}(\cdot)\ge0.6$ & 85.4 & 91.6 & 70.5 & 85.3 \\
        $\textsc{Score}(\cdot)\ge0.7$ & 78.7 & 85.5 & 62.7 & 80.4 \\
        \bottomrule
    \end{tabular}}
    \caption{Ablating branch-filtering threshold in \modelName{}.}
    \label{tab:abl_thresh}
\end{table}

\begin{table}[]
    \centering
    \resizebox{\linewidth}{!}{
    \begin{tabular}{lcccc}
    \toprule
         Step & Mean(s) & Std.(s) & Min.(s) & Max.(s) \\ \midrule
         Context Generation (all) & 78.3 & 12.1 & 55.2 & 102.4 \\
         Scoring + Fusion  &  3.2 &    0.8 &    2.1 &    5.3 \\
         nnInteractive & 1.1 & 0.4 & 0.5 & 2.3 \\
         \midrule
         \modelName{} (full) & 82.6 & 12.8 & 58.1 & 109.2 \\
         \bottomrule
    \end{tabular}}
    \caption{Runtime (in seconds) of each module of \modelName{}.}
    \label{tab:runtime}
\end{table}

\keypoint{Failure cases.}
\modelName{} struggles on pelvic MRI, particularly rectum segmentation in MOGaMBO~\cite{mogambo}. We attribute this to multi-branch failure under weak anatomical priors, especially when textual guidance is unavailable since BiomedParse does not cover pelvic structures. Such cases highlight where human-in-the-loop correction remains necessary, while \modelName{} can still scale automatic prompting for more reliable annotation settings.

\section{Conclusion}

In this work, we presented \modelName{}, a training-free framework for universal in-context segmentation of 3D medical volumes. It decouples contextual prior generation from mask prediction by fusing structural, semantic, anatomy-aware, and spatial cues, while filtering unreliable contexts before auto-generating dense prompts for \texttt{nnInteractive}. Across 7 intra-dataset, $6$ cross-domain ($=13$ uni-modal) and $12$ cross-modal ICS tasks, \modelName{} shows strong generalization across tasks and establishes a new benchmark for 3D medical ICS.

\section*{Acknowledgments}
\label{sec:acknowledgments}
This research was, in part, funded by the National Institutes of Health (NIH) under other transactions 1OT2OD038045 and NIAMS 1R01AR082684. The views and conclusions contained in this document are those of the authors and should not be interpreted as representing official policies, either expressed or implied, of the NIH.

{
    \small
    \bibliographystyle{ieeenat_fullname}
    \bibliography{main}
}

\newpage
\appendix
\section*{Supplementary Material}
\addcontentsline{toc}{section}{Supplementary Material}
\input{supplemental_body}

\end{document}

%% file: preamble.tex
\usepackage[T1]{fontenc}
\usepackage{amsmath}
\usepackage{amssymb} %
\usepackage{pifont}  %
\usepackage{xspace}
\usepackage{xcolor}
\usepackage{tikz}
\usepackage[export,collect]{adjustbox} %
\usepackage{mdframed}
\usepackage{graphicx,verbatim}
\usepackage[table]{xcolor}
\usepackage[normalem]{ulem}
\newcommand{\keypoint}[1]{\vspace{0.1cm}\noindent\textbf{#1}}
\usepackage{colortbl}
\usepackage{amsfonts}
\usepackage{color,xcolor}
\definecolor{LightGray}{rgb}{0.95,0.95,0.95}
\definecolor{LightBlue}{rgb}{0.85,0.91,0.98}
\usepackage{multirow}
\usepackage{booktabs}
\usepackage{enumitem}
\usepackage{pifont}

\usepackage{wrapfig}
\usepackage{pgfplots}
\pgfplotsset{compat=1.18} %
\usepackage[most]{tcolorbox}
\tcbset{
  highlightbox/.style={
    enhanced,
    colback=yellow!20,
    colframe=yellow!20,
    arc=6pt,
    boxrule=0pt,
    left=6pt, right=6pt, top=4pt, bottom=4pt,
    width=\linewidth,
    sharp corners=downhill,
  }
}

\def\modelName{{\texttt{\textcolor{blue}{\textbf{UniMedMICS}}}}\xspace}

%% file: tables/intra_dataset.tex
\begin{table}[t]
\scriptsize %
\centering
\renewcommand{\arraystretch}{1.2} %
\setlength{\tabcolsep}{3.0pt}      %

\resizebox{\linewidth}{!}{
\begin{tabular}{l cccc @{\hspace{6pt}} cccc @{\hspace{6pt}} cccc @{\hspace{6pt}} cc @{\hspace{6pt}} ccc}
    \toprule
    \multirow{2}{*}{\textbf{Method}}
    & \multicolumn{4}{c}{\textbf{BTCV}} 
    & \multicolumn{4}{c}{\textbf{CHAOS-T1w}} 
    & \multicolumn{4}{c}{\textbf{CHAOS-T2w}}
    & \multicolumn{2}{c}{\textbf{MOGaMBO}}
    & \multicolumn{3}{c}{\textbf{Single-Organ Datasets}} \\
    \cmidrule(lr){2-5} \cmidrule(lr){6-9} \cmidrule(lr){10-13} \cmidrule(lr){14-15} \cmidrule(lr){16-18}
    
    & \textbf{Liv} & \textbf{L.Kid} & \textbf{R.Kid} & \textbf{Spl}
    & \textbf{Liv} & \textbf{L.Kid} & \textbf{R.Kid} & \textbf{Spl}
    & \textbf{Liv} & \textbf{L.Kid} & \textbf{R.Kid} & \textbf{Spl}
    & \textbf{Bladder} & \textbf{Rectum}
    & \textbf{Spleen} & \textbf{Heart} & \textbf{Liver} \\
    
    \midrule
    SSL-ALPNet~\cite{ssl-alp}   & 72.4 & 67.4 & 64.8 & 65.7 & 71.6 & 60.3 & 57.8 & 48.3 & 78.9 & 75.0 & 84.8 & 60.5 & 51.4 & \textbf{62.3} & 76.7 & 67.4 & 81.6 \\
    PATNet~\cite{lei2022cross}       & 43.7 & 12.7 & 15.9 & 15.3 & 31.6 & 9.1 & 7.7 & 8.7 & 36.5 & 13.5 & 14.7 & 22.4 & 17.2 & 3.9 & 12.6 & 11.8 & 49.4 \\
    Q-Net~\cite{qnet}        & 83.3 & 78.7 & 65.0 & 79.5 & 74.4 & 57.7 & 39.7 & 60.8 & 80.0 & 71.0 & 61.9 & 77.6 & 46.9 & 51.7 & 80.3 & 64.9 & 77.1 \\
    RPT~\cite{zhu2023few}          & 87.8 & 79.4 & 67.0 & 75.9 & 74.6 & 51.1 & 42.8 & 60.2 & 77.1 & 70.3 & 57.5 & 77.7 & 41.3 & 59.2 & 82.7 & 70.8 & 88.9 \\
    SegIC~\cite{segIC}         & 25.0 & 4.1 & 4.3 & 6.4 & 24.5 & 4.8 & 4.9 & 7.0 & 24.7 & 5.3 & 5.7 & 7.3 & 7.7 & 2.9 & 6.2 & 3.2 & 24.2 \\
    UniverSeg~\cite{universeg}    & 83.1 & 64.4 & 55.6 & 58.3 & 78.7 & 44.3 & 51.8 & 37.6 & 79.3 & 74.6 & 83.3 & 53.1 & 40.3 & 51.4 & 61.9 & 60.8 & 85.6 \\
    Tyche~\cite{tyche}        & 76.8 & 52.2 & 58.4 & 48.3 & 80.0 & 32.8 & 46.7 & 44.9 & 79.4 & 74.2 & 77.3 & 44.2 & 42.2 & 39.3 & 52.2 & 59.4 & 83.8 \\
    CoWPro~\cite{cowpro}       & 65.5 & 30.7 & 51.2 & 46.9 & 70.8 & 34.3 & 49.4 & 34.2 & 69.4 & 57.7 & 57.8 & 43.5 & 39.3 & 55.1 & 53.0 & 63.3 & 71.2 \\
    MAUP~\cite{zhu2025maup}         & 61.8 & 19.1 & 26.8 & 12.1 & 54.4 & 17.1 & 20.7 & 15.7 & 53.2 & 18.3 & 27.5 & 15.2 & 23.7 & 13.4 & 15.1 & 13.9 & 58.2 \\
    FAMNet~\cite{famnet}       & 82.6 & 71.1 & 66.5 & 71.1 & 68.7 & 43.2 & 47.6 & 48.3 & 69.7 & 66.2 & 71.4 & 71.9 & 46.3 & 41.8 & 71.5 & 56.0 & 86.5 \\
    C-Graph~\cite{bo2025contrastive}      & 64.7 & 60.2 & 62.2 & 57.3 & 75.9 & 53.3 & 63.5 & 60.7 & 76.5 & 73.7 & 83.7 & 81.9 & 39.4 & 52.4 & 63.5 & 71.7 & 72.8 \\
    WS-ICL~\cite{wsicl}     & 56.9 & 47.7 & 41.6 & 34.9 & 86.7 & 42.8 & 54.5 & 57.0 & 62.8 & 50.4 & 73.0 & 64.7 & 18.5 & 29.1 & 20.7 & 56.8 & 83.5 \\
    INSID3~\cite{insid3}       & 40.9 & 6.7 & 7.1 & 10.5 & 33.7 & 7.0 & 7.3 & 9.1 & 37.4 & 9.9 & 10.7 & 12.5 & 10.9 & 4.6 & 9.9 & 10.9 & 37.2 \\
    \rowcolor{LightBlue}
    \modelName{} & \textbf{95.7} & \textbf{83.5} & \textbf{71.4} & \textbf{88.7} & \textbf{90.8} & \textbf{81.6} & \textbf{83.3} & \textbf{83.3} & \textbf{93.2} & \textbf{89.8} & \textbf{94.0} & \textbf{90.6} & \textbf{56.1} & 44.7 & \textbf{92.7} & \textbf{85.2} & \textbf{97.0} \\
    \bottomrule
\end{tabular}}
\caption{\textbf{Intra-dataset} ICS results. Single organ datasets are MSD-Spleen, MSD-Heart (left atrium) and CHAOS-Liver-CT.}
\label{tab:intradataset}
\end{table}

%% file: tables/intra_domain_cross_dataset.tex
\begin{table}
    \footnotesize
    \centering
    \renewcommand{\arraystretch}{1.2}
    \setlength{\tabcolsep}{3pt}
    \resizebox{\linewidth}{!}{
    \begin{tabular}{l cc @{\hspace{10pt}} cc @{\hspace{10pt}} cccc @{\hspace{10pt}} cccc}
        \toprule
        \multirow{2}{*}{\textbf{Method}} & 
        \multicolumn{1}{c}{\textbf{S: BTCV}} & 
        \multicolumn{1}{c}{\textbf{S: Spleen}} & 
        \multicolumn{1}{c}{\textbf{S: BTCV}} &
        \multicolumn{1}{c}{\textbf{S: Liver}} &
        \multicolumn{4}{c}{\textbf{CHAOS-T1w $\rightarrow$ CHAOS-T2w}} &
        \multicolumn{4}{c}{\textbf{CHAOS-T2 $\rightarrow$ CHAOS-T1w}} \\
        \cmidrule(lr){2-3} \cmidrule(lr){4-5} \cmidrule(lr){6-9} \cmidrule(lr){10-13}
        & \textbf{Q: Spleen} & \textbf{Q: BTCV} & \textbf{Q: Liver} & \textbf{Q: BTCV}
        & \textbf{Liv} & \textbf{L.Kid} & \textbf{R.Kid} & \textbf{Spl}
        & \textbf{Liv} & \textbf{L.Kid} & \textbf{R.Kid} & \textbf{Spl} \\
        \midrule
        SSL-ALPNet~\cite{ssl-alp}   & 76.6 & 73.6 & 79.6 & 75.3 & 71.6 & 44.8 & 50.2 & 54.9 & 71.9 & 54.0 & 53.4 & 47.2 \\
        PATNet~\cite{lei2022cross}       & 15.0 & 13.9 & 38.4 & 44.8 & 37.4 & 11.6 & 10.8 & 10.1 & 37.6 & 11.1 & 11.8 & 13.5 \\
        Q-Net~\cite{qnet}        & 86.4 & 76.5 & 89.2 & 73.6 & 67.5 & 44.5 & 53.1 & 68.2 & 76.0 & 28.1 & 25.2 & 33.4 \\
        RPT~\cite{zhu2023few}         & 80.7 & 79.5 & 87.1 & 83.1 & 71.9 & 48.4 & 57.6 & 65.8 & 73.4 & 27.6 & 30.1 & 39.6 \\
        SegIC~\cite{segIC}        & 6.2 & 6.4 & 24.2 & 25.0 & 24.7 & 5.3 & 5.7 & 7.3 & 24.5 & 4.8 & 4.9 & 7.0 \\
        UniverSeg~\cite{universeg}    & 67.5 & 46.0 & 87.8 & 79.7 & 68.1 & 37.4 & 33.1 & 31.0 & 69.8 & 38.8 & 15.6 & 3.9 \\
        Tyche~\cite{tyche}        & 58.3 & 36.8 & 87.3 & 73.5 & 82.2 & 8.4 & 12.9 & 7.2 & 70.1 & 29.3 & 23.8 & 25.0 \\
        CoWPro~\cite{cowpro}       & 54.1 & 51.4 & 70.7 & 68.4 & 68.2 & 49.8 & 60.6 & 39.9 & 71.4 & 43.7 & 49.7 & 42.4 \\
        MAUP~\cite{zhu2025maup}         & 12.1 & 14.8 & 53.7 & 56.0 & 39.1 & 11.3 & 24.2 & 11.6 & 45.3 & 17.5 & 20.3 & 16.3 \\
        FAMNet~\cite{famnet}       & 74.3 & 72.2 & 81.3 & 88.7 & 68.2 & 43.0 & 73.3 & 60.8 & 68.0 & 18.8 & 17.9 & 24.9 \\
        C-Graph~\cite{bo2025contrastive}      & 64.4 & 63.8 & 66.7 & 69.6 & 64.6 & 66.4 & 65.6 & 57.6 & 70.6 & 39.8 & 41.7 & 51.1 \\
        WS-ICL~\cite{wsicl}      & 34.9 & 23.4 & 22.6 & 26.6 & 73.7 & 15.9 & 12.7 & 15.1 & 64.4 & 10.8 & 10.7 & 7.3 \\
        INSID3~\cite{insid3}       & 9.9 & 10.7 & 37.4 & 39.8 & 38.3 & 8.0 & 9.4 & 9.1 & 33.1 & 7.4 & 7.4 & 7.8 \\
        \rowcolor{LightBlue}
        \modelName{} & \textbf{92.4} & \textbf{90.1} & \textbf{96.9} & \textbf{92.5} & \textbf{92.7} & \textbf{71.9} & \textbf{74.2} & \textbf{72.8} & \textbf{91.6} & \textbf{71.7} & \textbf{86.0} & \textbf{81.6}  \\
        
        \bottomrule
    \end{tabular}
    }
    \caption{\textbf{Cross-domain} ICS results. ``S''=support, ``Q''=query.}
    \label{tab:crossdomain}
\end{table}

%% file: tables/cross-modal-horizontal.tex
\begin{table*}[t]
    \tiny
    \centering
    \renewcommand{\arraystretch}{1.15}
    \setlength{\tabcolsep}{2pt}

    \resizebox{\textwidth}{!}{%
    \begin{tabular}{l cccc cccc cc cc cccc cccc cc cc}
        \toprule
        \multirow{2}{*}{\textbf{Method}}
        & \multicolumn{4}{c}{\textbf{BTCV $\rightarrow$ CHAOS-T1w}}
        & \multicolumn{4}{c}{\textbf{BTCV $\rightarrow$ CHAOS-T2w}}
        & \multicolumn{2}{c}{\textbf{S: Spleen-CT}}
        & \multicolumn{2}{c}{\textbf{S: Liver-CT}}
        & \multicolumn{4}{c}{\textbf{CHAOS-T1w $\rightarrow$ BTCV}}
        & \multicolumn{4}{c}{\textbf{CHAOS-T2w $\rightarrow$ BTCV}}
        & \multicolumn{2}{c}{\textbf{S: CHAOS-T1w}}
        & \multicolumn{2}{c}{\textbf{S: CHAOS-T2w}} \\
        \cmidrule(lr){2-5}
        \cmidrule(lr){6-9}
        \cmidrule(lr){10-11}
        \cmidrule(lr){12-13}
        \cmidrule(lr){14-17}
        \cmidrule(lr){18-21}
        \cmidrule(lr){22-23}
        \cmidrule(lr){24-25}

        & \textbf{Liv} & \textbf{L.Kid} & \textbf{R.Kid} & \textbf{Spl}
        & \textbf{Liv} & \textbf{L.Kid} & \textbf{R.Kid} & \textbf{Spl}
        & \textbf{Q: T1w} & \textbf{Q: T2w}
        & \textbf{Q: T1w} & \textbf{Q: T2w}
        & \textbf{Liv} & \textbf{L.Kid} & \textbf{R.Kid} & \textbf{Spl}
        & \textbf{Liv} & \textbf{L.Kid} & \textbf{R.Kid} & \textbf{Spl}
        & \textbf{Q: Spl-CT} & \textbf{Q: Spl-CT}
        & \textbf{Q: Liv-CT} & \textbf{Q: Liv-CT} \\
        \midrule

        SSL-ALPNet~\cite{ssl-alp}
        & 78.6 & 62.0 & 55.9 & 59.3
        & 75.0 & \textbf{78.9} & \textbf{82.5} & 61.2
        & 52.7 & 60.1
        & 79.2 & 74.3
        & 65.3 & 60.9 & 58.2 & 60.3
        & 73.4 & 64.2 & 65.6 & 55.1
        & 69.6 & 73.1
        & 76.9 & 80.3 \\

        PATNet~\cite{lei2022cross}
        & 47.8 & 16.0 & 17.8 & 17.5
        & 46.2 & 22.7 & 21.8 & 23.9
        & 17.9 & 24.6
        & 45.3 & 46.5
        & 32.2 & 7.6 & 6.2 & 7.8
        & 36.9 & 10.1 & 10.9 & 11.3
        & 6.9 & 9.9
        & 26.5 & 34.3 \\

        Q-Net~\cite{qnet}
        & 81.9 & 49.4 & 50.7 & 56.7
        & 71.1 & 46.1 & 57.7 & 66.0
        & 55.6 & 66.5
        & 62.7 & 57.2
        & 78.4 & 40.9 & 39.1 & 58.2
        & 79.0 & 40.7 & 29.8 & 61.8
        & 61.9 & 60.3
        & 77.3 & 78.8 \\

        RPT~\cite{zhu2023few}
        & 85.7 & 41.7 & 53.9 & 54.4
        & 78.1 & 50.3 & 57.7 & 68.1
        & 59.1 & 67.6
        & 83.0 & 73.1
        & 76.5 & 43.0 & 43.9 & 51.1
        & 77.5 & 32.6 & 39.6 & 57.5
        & 56.5 & 60.1
        & 77.1 & 77.7 \\

        SegIC~\cite{segIC}
        & 24.5 & 4.8 & 4.9 & 7.0
        & 24.7 & 5.3 & 5.7 & 7.3
        & 7.0 & 7.3
        & 24.5 & 24.7
        & 25.0 & 4.1 & 4.3 & 6.4
        & 25.0 & 4.1 & 4.3 & 6.4
        & 6.2 & 6.2
        & 24.2 & 24.2 \\

        UniverSeg~\cite{universeg}
        & 78.1 & 25.4 & 32.4 & 27.5
        & 70.0 & 70.8 & 58.8 & 62.4
        & 14.3 & 58.2
        & 77.1 & 65.2
        & 71.1 & 20.1 & 34.2 & 12.6
        & 75.0 & 53.5 & 60.1 & 45.7
        & 14.4 & 44.1
        & 71.7 & 76.7 \\

        Tyche~\cite{tyche}
        & 74.6 & 40.0 & 37.5 & 36.7
        & 80.7 & 81.5 & 73.8 & 68.1
        & 5.6 & 43.6
        & 71.1 & 74.6
        & 76.3 & 9.5 & 26.3 & 27.5
        & 74.6 & 39.4 & 48.9 & 56.9
        & 23.7 & 62.6
        & 79.7 & 75.3 \\

        CoWPro~\cite{cowpro}
        & 68.9 & 40.9 & 48.2 & 41.1
        & 66.9 & 43.7 & 53.3 & 38.5
        & 33.5 & 35.8
        & 73.7 & 72.2
        & 65.5 & 32.1 & 54.3 & 42.2
        & 65.5 & 41.3 & 52.2 & 49.7
        & 45.9 & 54.4
        & 67.3 & 71.5 \\

        MAUP~\cite{zhu2025maup}
        & 52.1 & 16.3 & 20.2 & 17.1
        & 61.4 & 11.1 & 22.7 & 8.6
        & 18.1 & 14.4
        & 46.5 & 55.3
        & 51.7 & 18.7 & 26.7 & 15.8
        & 56.2 & 21.9 & 27.6 & 16.9
        & 13.6 & 15.4
        & 38.5 & 54.1 \\

        FAMNet~\cite{famnet}
        & 80.1 & 40.4 & 42.9 & 50.8
        & 77.5 & 49.6 & 61.0 & 60.0
        & 52.7 & 63.6
        & 85.8 & 79.1
        & 67.1 & 41.5 & 42.9 & 49.1
        & 72.5 & 40.3 & 26.7 & 43.3
        & 53.4 & 57.9
        & 64.4 & 72.2 \\

        C-Graph~\cite{bo2025contrastive}
        & 69.3 & 41.4 & 42.8 & 43.5
        & 70.9 & 78.0 & 83.0 & 63.4
        & 42.0 & 52.1
        & 70.9 & 75.8
        & 60.4 & 45.8 & 47.8 & 39.5
        & 66.0 & 32.4 & 46.7 & 57.1
        & 60.4 & 60.0
        & 60.3 & 56.1 \\

        WS-ICL~\cite{wsicl}
        & 66.9 & 10.1 & 10.4 & 17.0
        & 45.0 & 13.8 & 12.9 & 31.3
        & 17.8 & 11.0
        & 37.4 & 24.5
        & 55.4 & 14.1 & 13.3 & 31.2
        & 28.2 & 4.4 & 7.3 & 11.0
        & 51.4 & 29.7
        & 49.9 & 39.3 \\

        INSID3~\cite{insid3}
        & 33.9 & 6.7 & 7.1 & 8.8
        & 37.5 & 9.3 & 10.4 & 10.8
        & 8.7 & 11.1
        & 33.3 & 37.3
        & 38.5 & 6.7 & 7.2 & 10.5
        & 39.7 & 7.0 & 7.4 & 9.0
        & 9.2 & 8.5
        & 37.9 & 36.5 \\

        \rowcolor{LightBlue}
        \modelName{}
        & \textbf{95.3} & \textbf{72.6} & \textbf{73.4} & \textbf{85.1}
        & \textbf{95.6} & 77.5 & 78.3 & \textbf{88.9}
        & \textbf{89.7} & \textbf{90.5}
        & \textbf{96.9} & \textbf{97.0}
        & \textbf{92.1} & \textbf{67.9} & \textbf{75.4} & \textbf{80.9}
        & \textbf{93.2} & \textbf{67.8} & \textbf{81.8} & \textbf{89.5}
        & \textbf{85.8} & \textbf{91.8}
        & \textbf{91.8} & \textbf{93.3} \\

        \bottomrule
    \end{tabular}%
    }

    \caption{\textbf{Cross-modal} ICS empirical results; CT$\to$MRI transfers in the left and MRI$\to$CT transfers are on the right.}
    \label{tab:crossmodal}
\end{table*}

%% file: supplemental_body.tex
\keypoint{Outline.}
In the supplementary material, we include a broader discussion (Sec.~\ref{sec:supp_disc}) on the practical utility of \modelName{}, describe the closely aligned works in more detail (Sec.~\ref{sec:relwork}), add extended descriptions of the datasets (Sec.~\ref{sec:dataset}) and experimental details (Sec.~\ref{sec:exp}), and some more ablations and analyses (Sec.~\ref{sec:more_abl}) of our work.

\section{Discussion}\label{sec:supp_disc}

\keypoint{Broader implications.} \modelName{} unlocks a diverse set of cross-domain and cross-modality 3D medical image segmentation tasks with broad generalization. The primary challenge it tackles is the realistic clinical setting where there might be some annotated data on a given modality and none on the other, with both describing similar anatomical regions. That is where \modelName{} can be used  to obtain robust volumetric segmentations, which may be further refined by radiologists as necessary. This may be cross-modality pairs or image pairs using the same modality, both either within one dataset or across datasets. 

\keypoint{Modular approach.} \modelName{} separates creating a contextual prior generation from the final segmentation task. It  is based on structural, domain-invariant, semantic, and anatomical priors which are adaptively fused to obtain the input prompt for an interactive segmentation model; we use nnInteractive. The adaptive fusion strategy handles branch exclusion, i.e., the exclusion of a particular contextual prior, via score-based filtering. This makes it a highly modular framework that enables newer modules to be added or replaced. For example, the interactive segmentation approach could easly be replaced by newer and more powerful methods once they become available. This modular approach also seamlessly aligns with the current trend of agentic AI frameworks in medical imaging~\cite{wu2026towards, zhao2026clinical}, where context branches can be considered as ``tools'' invoked by an agent, while \texttt{nnInteractive} plays the role of an external agent/API. The language-driven anatomical prior module also aligns perfectly with LLM-aided agentic systems. 

\section{Related Work}\label{sec:relwork}

\subsection{Cross-Domain Segmentation} 

With medical images having high degrees of variabities, e.g., based on difference in image acquisition on modality differences , there have been works to explore transfering segmentation knowledge across domains. Cross-domain \textit{(one-shot)} segmentation~\cite{ssl-alp, cowpro, zhu2025maup, qnet, famnet, bo2025contrastive} aims at obtaining cross-domain-matched representations through semantic prototypical learning~\cite{ssl-alp, cowpro}, suppressing domain-specific frequency components~\cite{famnet}, contrastive graph matching~\cite{bo2025contrastive}, among others. While these directions are promising, they are limited to 2D slices only, exhibit weak segmentation performance under distribution shifts, and are not scalable asthey have to be separately trained for each new cross-domain task~\cite{cowpro, qnet, famnet}. This motivates a shift away from cross-domain towards more general-purpose in-context segmentation~\cite{universeg, tyche}, and developing such a framework to handle cross-domain/modality shifts. This is precisely what our \modelName{} approach does.

\subsection{In-Context Segmentation} 

Originating from the natural language processing (NLP) literature~\cite{nlp_prompting, dong2024survey}, In-Context-Learning emerged as a powerful paradigm to adapt pre-trained large language models to specific tasks using one or a few exemplars as additional context inputs. Recently, this paradigm has been translated to dense visual tasks -- \textit{segmentation} in particular. Early attempts including Painter~\cite{painter} and SegGPT~\cite{segGPT} defined in context segmentation (ICS) as a colorization problem to apply specific colors for corresponding target objects through contextual examples. More recent works such as SegIC~\cite{segIC}, Matcher~\cite{matcher} and INSID3~\cite{insid3} leverage self-supervised pre-trained visual feature extractors like the DINO family~\cite{dino,oquab2023dinov2,dinov3} to compute cross-image semantic similarities that establish correspondences across the query and contextual exemplar for ICS. However, we note that while these methods are promising, they are primarily designed for natural images, where domain shift is lower compared to medical images~\cite{visionfmseccv, chattopadhyay2025zeroshot}. There have been a few recent works on ICS for medical images as well, such as UniverSeg~\cite{universeg}, Tyche~\cite{tyche}, AtlasSegFM~\cite{atlassegfm} and WS-ICL~\cite{wsicl}. Specifically, \textit{all} these methods are designed for within-modality ICS and hence are suboptimal when faced with distribution or modality shifts without perhaps non-trivial re-training with redesigned multimodal tasks. Furthermore, UniverSeg and Tyche are limited to 2D slices only, which hinders them from achieving faithful full-resolution 3D segmentation. In contrast, \modelName{} provides a generalizable framework that is training-free, leverages domian-invariant, structural, and semantic priors that are well-established in literature~\cite{anatomix,unigradicon,biomedparse}, and performs full-scale volumetric segmentation of 3D medical images across domains and modalities.

\subsection{Promptable Segmentation Models}

Since the release of Meta’s Segment Anything Model (SAM)~\cite{sam}, there has been rapid progress in developing promptable foundation segmentation models across domains, including 2D and 3D medical imaging~\cite{medsam, sam_med2d, sammed3d, segvol, vista3d, biomedparse, nninteractive}. While manual interactive segmentation is very effective for obtaining high-quality segmentations, it is not scalable to large databases with multiple structures to segment. This motivates us to recast the prompting paradigm from manual, user-driven to automated, model-driven, that are obtained from discriminative regions-of-interest (ROI). In \modelName{}, we leverage the contextual exemplars to construct robust region-discriminative (foreground vs background) spatial ROI prompts, which are plugged into nnInteractive a recent visual promptable 3D segmentation model \texttt{nnInteractive}~\cite{nninteractive} for generating the final output, enabling high-quality segmentation by leveraging the strong segmentation capabilites of the foundational model, yet making use of contextual exemplars for rapid automated visual prompt generation that can be scaled up to larger databases.

\section{Additional Experimental Details}

\subsection{Datasets}\label{sec:dataset}

We evaluated \modelName{} across 7 datasets spanning various anatomies, modalities, and imaging sequences. They include:

\begin{itemize}
    \item \textbf{BTCV} from the MICCAI 2015 Beyond The Cranial Vault Challenge~\cite{btcv}, comprising $30$ CT volumes with abdominal organ annotations.
    \item \textbf{CHAOS} from the Combined Healthy Abdominal Organ Segmentation Challenge~\cite{chaos}, which provides \textit{three} abdominal datasets -- \textbf{T1}- and \textbf{T2}-weighted MRI sequences having $20$ annotated volumes in each, along with a \textbf{Liver-CT} dataset with $20$ contrast-injected abdominal CTs with only liver annotations. 
    \item \textbf{Medical Segmentation Decathlon} challenge~\cite{decathlon} provides the \textbf{Spleen} dataset having $41$ spleen-annotated CT scans, and the \textbf{Heart} dataset comprising $20$ cardiac MRIs with left atrium annotations.
    \item \textbf{MOGaMBO}~\cite{mogambo}, a very recent pelvic MRI segmentation dataset, that comprises $94$ T2-weighted 3D MRI scans with bladder and rectum annotations.
\end{itemize}

\subsection{Evaluation Protocols}\label{sec:exp}

We evaluated \modelName{} on one-shot \uline{\textit{intra-dataset}}, \uline{\textit{cross-domain}} and \uline{\textit{cross-modal}} organ segmentation of 3D medical volumes. In each protocol, we provide a single support-query image pair as a test instance, where the support image comes with its annotated organ mask(s), along with the organ being queried for segmentation. 

\noindent Specifically, our protocols span across varying levels of domain shift:

\noindent \textbf{{(i)}} \textbf{{intra-dataset}}: both support and query image are from the same dataset and the same modality\footnote{We do not consider paired multimodal datasets here, rather we focus on the more challenging cross-domain cross-modal scenario as described below.}. This setting has the least domain discrepancy, since scans from the same data source would typically have a similar acquisition protocol, with only inter-subject variability or potentially scanner differences to account for. 

\noindent \textit{This setting includes each of the datasets mentioned above independently, with all possible sample pairings within each of them.}

\noindent \textbf{{(ii)}} \textbf{{cross-domain}}: support and query images are of the same modality, but from different domains i.e. cross-sequence or cross-dataset. Domain shift is greater here compared to  the \textit{intra-dataset} setting, owing to variability in acquisition protocol, resolution, imaging sequence, and demographics.

\noindent \textit{Under this protocol, we have} BTCV$\longleftrightarrow$MSD-Spleen \textit{(for spleen CT)}, BTCV$\longleftrightarrow$Liver-CT \textit{(for liver)}, \textit{and cross-sequence} CHAOS T1w$\longleftrightarrow$T2w MRI. \textit{All possible cross-dataset sample pairs are considered as support-query pairs.}

\noindent \textbf{{(iii)}} \textbf{{cross-modal}}: support and query images come from different imaging modalities (and datasets) altogether. This is the most challenging among the three settings (drastic drift in visual appearances) and accounts for the largest domain gap between support and query image pairs. 

\noindent \textit{For this protocol, we have} BTCV$\longleftrightarrow$CHAOS(T1w+T2w), Liver-CT$\longleftrightarrow$T1w+T2w \textit{for liver}, and MSD-Spleen$\longleftrightarrow$T1w+T2w \textit{for spleen. Similar to} \textbf{(ii)}, \textit{all possible cross-dataset pairs of samples are considered as support-query pairs.}

\noindent In total, we evaluated on $7$ intra-dataset, $6$ cross-domain ($=13$ uni-modal), and $12$ cross-modal ICS tasks, spanning single and multi-organ multimodal segmentation datasets. The evaluation pair counts per task is shown in \autoref{tab:pair_counts}. 

\vspace{5mm}
\begin{table}[tbh]
\centering
\small
\renewcommand{\arraystretch}{1.2}
\begin{tabular}{lc}
\hline
\textbf{Dataset pair} & \textbf{\# support-query pairs} \\
\hline
\multicolumn{2}{l}{\textit{\textbf{Intra-dataset}}} \\
BTCV  & 870 $(\times4)$ \\
CHAOS-T1w  & 380 $(\times4)$ \\
CHAOS-T2w  & 380 $(\times4)$ \\
Liver-CT  & 380 \\
MSD-Heart   & 380 \\
MSD-Spleen  & 1640 \\
MOGaMBO  & 8742 $(\times2)$ \\
\hline
\multicolumn{2}{l}{\textit{\textbf{Cross-domain}}} \\
BTCV $\longleftrightarrow$ MSD-Spleen & 1230 \\
Liver-CT $\longleftrightarrow$ BTCV & 600 \\
CHAOS-T2w $\longleftrightarrow$ CHAOS-T1w & 400 $(\times4)$ \\
\hline
\multicolumn{2}{l}{\textit{\textbf{Cross-modal}}} \\
BTCV $\longleftrightarrow$ CHAOS-T1w & 600 $(\times4)$ \\
BTCV $\longleftrightarrow$ CHAOS-T2w & 600 $(\times4)$ \\
Liver-CT $\longleftrightarrow$ CHAOS-T1w & 400 \\
Liver-CT $\longleftrightarrow$ CHAOS-T2w & 400 \\
MSD-Spleen $\longleftrightarrow$ CHAOS-T1w & 820 \\
MSD-Spleen $\longleftrightarrow$ CHAOS-T2w & 820 \\
\hline
\end{tabular}
\caption{Number of support-query pairs evaluated for each task. Note that each task is bidirectional i.e. support and query are exchanged for the reverse task. $(\times N)$ denotes $N$ organs for multi-organ datasets.}
\label{tab:pair_counts}
\end{table}

\section{Additional Ablations}\label{sec:more_abl}

\keypoint{Effect of scoring filter.} We ablate the scoring model filtering (described in main paper Sec. 2.4) and show results in \autoref{tab:abl1}. Removing the score-based filtering drops performance by large margins for cross-modal ICS, while for uni-modal ICS its effect is somewhat marginal. We therefore recommend keeping the simple filtering step for reliable segmentations under data heterogeneity.

\vspace{5mm}
\begin{table}[tbh]
\centering
\resizebox{\linewidth}{!}{
\begin{tabular}{lcccc}
\toprule
\textbf{Config.} & \textbf{BTCV} & \textbf{CHAOS-T2w} & \textbf{BTCV$\to$T2w} & \textbf{T2w$\to$BTCV} \\
\midrule
\textbf{w/o} scoring filter & 83.8 & \textbf{92.9} & 56.2 & 53.1 \\
\textbf{w/} scoring (\modelName{}) & \textbf{85.4} & 91.9 & \textbf{70.7} & \textbf{86.1} \\
\bottomrule
\end{tabular}}
\caption{Effect of the scoring filter in \modelName{}, very helpful for cross-modal settings to ensure faithful segmentation.}
\label{tab:abl1}
\end{table}

\keypoint{Prompt ordering.} We discussed prompt ordering caveats of nnInteractive~\cite{nninteractive} in Section 2.5 of the main paper. Here we conduct an oracle study (i.e. using the gold standard mask as the source of creating positive and negative prompts, following~\cite{chattopadhyay2026robustness}) ablation for prompt ordering with results in \autoref{tab:prompt_ordering}. We do not observe significant performance fluctuations across various orderings. It may be that case that this might change with a more varied set of prompts, e.g., by also including points or the lasso interaction of nnInteractive. We leave this as future work.

\vspace{5mm}
\begin{table}[tbh]
    \centering
    \scriptsize
    \setlength{\tabcolsep}{2.5pt}
    \renewcommand{\arraystretch}{1.08}
    \begin{tabular*}{\linewidth}{@{\extracolsep{\fill}}lcccc@{}}
        \toprule
        \textbf{Prompt order} 
        & \textbf{BTCV} 
        & \textbf{CHAOS-T2w} 
        & \textbf{BTCV$\to$T2w} 
        & \textbf{T2w$\to$BTCV} \\
        \midrule
        Default: Scribbles$\to$Bbox  & 92.0 & 92.9 & 70.5 & 89.2 \\
        Bbox-first                & 91.2 & 92.6 & 71.1 & 87.6 \\
        Neg. scribble first                & 89.9 & 93.0 & 70.1 & 89.3 \\
        Reversed: Bbox$\to$Scribbles. & 91.7 & 93.0 & 73.0 & 88.9 \\
        \bottomrule
    \end{tabular*}
    \caption{Prompt ordering oracle ablation study for the nnInteractive segmentation model. We do not observe significant  changes when the ordering is altered. However, the scribbles$\to$bounding-box pathway yields marginally better results than others, and we use this for \modelName{}.}
    \label{tab:prompt_ordering}
\end{table}

\vspace{5mm}
\begin{table}[tbh]
\centering
\resizebox{\linewidth}{!}{
\begin{tabular}{lcccc}
\toprule
\textbf{Config}. & \textbf{BTCV} & \textbf{CHAOS-T2w} & \textbf{BTCV$\to$T2w} & \textbf{T2w$\to$BTCV} \\
\midrule
\modelName{} & 85.4 & 91.9 & 70.7 & 86.1 \\
+ Point prompts & \textbf{86.6} & \textbf{92.4} & \textbf{73.2} & \textbf{86.8} \\
\bottomrule
\end{tabular}}
\caption{Adding point prompts to \modelName{} improves performance, but at the cost of extra computations.}
\label{tab:abl2}
\end{table}

\keypoint{What if we added point prompts?} While this is not our main method, we nonetheless conduct an additional experiment where we generated 2D point prompts for \texttt{nnInteractive}~\cite{nninteractive}, both positive and negative, as additional prompt channels. For this, we followed the point prompt generation procedure of MAUP~\cite{zhu2025maup}. Specifically, we sampled $5$ positive and $5$ negative points from our positive and negative scribble regions respectively, and encoded them to the appropriate channels of \texttt{nnInteractive} for inference. Addition of point prompts to \modelName{}, as shown in \autoref{tab:abl2}, improves performance -- especially on cross-modal tasks, but comes with the added cost of non-trivial prompt computation~\cite{zhu2025maup}. \modelName{} is flexible for different prompt types, and hence we suggest using points only if the benefits are truly significant.